\documentclass[12pt]{article}
\usepackage[a4paper,top=26mm,bottom=28mm,left=26mm,right=26mm,
            headheight=16pt,headsep=7mm,footskip=12mm]{geometry}
\usepackage[T1]{fontenc}
\usepackage{amsmath}
\usepackage{newtxtext,newtxmath}
\usepackage{booktabs,array,multirow}
\usepackage{graphicx}
\usepackage{pdfpages}
\usepackage[table]{xcolor}
\usepackage{caption}
\usepackage{titlesec}
\usepackage{fancyhdr}
\usepackage{enumitem}
\usepackage[numbers,sort&compress]{natbib}
\usepackage[protrusion=true,expansion=true,tracking=true]{microtype}

\definecolor{linkblue}{HTML}{1F3F6E}   
\definecolor{rulegray}{gray}{0.70}
\definecolor{headgray}{gray}{0.40}

\usepackage[colorlinks=true,linkcolor=linkblue,citecolor=linkblue,
            urlcolor=linkblue,filecolor=linkblue,hyperfootnotes=false]{hyperref}
\hypersetup{
  pdftitle={Learning to Measure: Differentiable Feature Networks for Physical Signals},
  pdfauthor={Beining Pan, Chongwen Sun, Yixiao Chen, Guanqi Chen, Xinyuan Wei},
}

\setlist{itemsep=2pt,topsep=5pt,parsep=0pt,leftmargin=1.6em}
\titleformat{\section}{\large\bfseries}{\thesection}{0.7em}{}
\titleformat{\subsection}{\normalsize\bfseries}{\thesubsection}{0.7em}{}
\titleformat{\subsubsection}{\normalsize\itshape}{\thesubsubsection}{0.7em}{}
\titlespacing*{\section}{0pt}{2.0ex plus 0.6ex minus 0.3ex}{1.0ex plus 0.2ex}
\titlespacing*{\subsection}{0pt}{1.7ex plus 0.5ex minus 0.3ex}{0.7ex plus 0.2ex}
\titlespacing*{\subsubsection}{0pt}{1.4ex plus 0.4ex minus 0.2ex}{0.5ex plus 0.1ex}

\fancypagestyle{plain}{%
  \fancyhf{}
  \fancyfoot[C]{\small\thepage}
  
}

\renewcommand{\footnoterule}{\kern-3pt{\color{rulegray}\hrule width 0.3\linewidth height 0.4pt}\kern2.6pt}
\newcommand{\pp}{\ensuremath{\,\mathrm{pp}}}     
\newcommand{\kHz}{\ensuremath{\,\mathrm{kHz}}}
\newcommand{\mm}{\ensuremath{\,\mathrm{mm}}}
\newcommand{\ms}{\ensuremath{\,\mathrm{ms}}}
\DeclareMathOperator{\Cov}{Cov}
\DeclareMathOperator{\Var}{Var}
\DeclareMathOperator{\E}{\mathbb{E}}

\makeatletter
\newcommand{\authornote}[1]{\begingroup
  \renewcommand\thefootnote{}%
  \renewcommand\@makefntext[1]{\noindent\raggedright\footnotesize##1}%
  \footnotetext{#1}\endgroup}
\makeatother

\begin{document}

\thispagestyle{plain}
\begin{center}
\vspace*{2mm}
{\LARGE\bfseries Learning to Measure:\\[0.25em]
 Differentiable Feature Networks for Physical Signals\par}
\vspace{1.4em}
{\large
Beining Pan\textsuperscript{*}\quad
Chongwen Sun\textsuperscript{*}\quad
Yixiao Chen\quad
Guanqi Chen\quad
Xinyuan Wei\textsuperscript{\dag}\par}
\vspace{0.6em}
{\small\itshape Department of Physics, Fudan University, 220 Handan Road, Shanghai 200433, China\par}
\end{center}
\authornote{%
\textsuperscript{*}These authors contributed equally.\quad
\textsuperscript{\dag}Corresponding author: \href{mailto:xinyuanwei@fudan.edu.cn}{xinyuanwei@fudan.edu.cn}.\\
\mbox{Beining Pan: \href{mailto:24300190002@m.fudan.edu.cn}{24300190002@m.fudan.edu.cn}, ORCID \href{https://orcid.org/0009-0006-6919-9822}{0009-0006-6919-9822}.}\quad
\mbox{Chongwen Sun: ORCID \href{https://orcid.org/0009-0001-0979-1959}{0009-0001-0979-1959}.}}
\vspace{1.2em}

\begin{center}
\begin{minipage}{0.94\linewidth}
{\small\bfseries Abstract}\par\vspace{0.45em}
{\small\linespread{1.06}\selectfont
In physical experiments, analyzing observational signals amounts to constructing a mapping from raw measurements to underlying physical properties. Two paradigms currently dominate this task. End-to-end neural networks learn the mapping directly from data and achieve strong predictive accuracy, yet their internal representations rarely admit clear physical interpretation. Handcrafted feature engineering, by contrast, proceeds in two stages: a fixed processing pipeline grounded in physical analysis extracts intermediate representations with explicit physical meaning, upon which a compact classifier is trained. Although the resulting intermediate quantities are interpretable, the optimal parameters of the processing pipeline cannot generally be determined a priori. An ideal approach would combine both strengths: jointly optimizing processing parameters from data under the predictive objective while keeping every intermediate representation physically explicit. To this end, we introduce \emph{differentiable feature networks}. Guided by physical analysis of the system, the researcher specifies the operations through which high-value physical features should be extracted, assembles them into a Differentiable Physical Front-end (DPF), and couples it to a low-capacity downstream classifier. Trained end-to-end on the predictive objective alone, front-end parameters and classifier weights are jointly determined via gradient optimization without a priori parameter tuning or exhaustive ablation search. Across two physical measurement tasks, our method generalizes effectively across unseen experimental conditions: on a steel-plate thickness task, front-end adaptation outperforms both fixed-feature and end-to-end baselines; on a rotating-prism side-count task, it achieves high accuracy without tachometer input, comparable to a matched-budget convolutional network while yielding order-domain measurement rules that transfer directly into classical signal-processing pipelines. Post-training verification confirms that the learned front-end parameters and intermediate features align with physical expectations, and the resulting feature-processing strategies in turn deepen our understanding of the underlying physical mechanisms.\par}
\vspace{0.8em}
{\small\textit{Keywords:} differentiable programming, physics-guided machine learning, interpretable machine learning, learnable feature extraction, physical measurement, cross-condition generalization.\par}
\end{minipage}
\end{center}
\vspace{0.8em}

\section{Introduction}
\label{sec:intro}

Machine learning is increasingly applied to experimental physics data, matching or surpassing classical methods in predictive accuracy across many tasks. In scientific inquiry, however, accurate prediction is only part of the objective: researchers must also understand what cues a model relies upon, whether those cues map onto established physical pictures, and whether the resulting conclusions can be independently verified. Retaining physical interpretability without sacrificing predictive performance has therefore become a central challenge for scientific machine learning. In experimental measurement, this challenge takes a concrete form: how to construct the mapping from observed signals to physical properties.

Traditional handcrafted feature engineering relies on physical priors to specify a fixed feature-extraction map $\Phi$, and then trains a predictor $g_\phi$ on the resulting physical representation $z$: $x \xrightarrow{\;\Phi\;} z \xrightarrow{\;g_\phi\;} \hat{y}$. Yet physical theory often indicates only which signal characteristics are worth measuring, without uniquely determining the concrete extraction scheme suited to real observations (such as frequency band centers, bandwidths, temporal windows, and reference coordinates). When multiple physical factors are coupled, a single observable seldom suffices to resolve the target property; as the space of candidate measurement schemes and parameters expands, designing effective features by hand becomes increasingly difficult. End-to-end deep learning automates feature extraction, but physical experiments typically provide independent calibration only for the final target $y$, leaving intermediate physical quantities unsupervised. Optimizing a neural network solely under a predictive loss offers no guarantee that internal representations correspond to well-defined physical quantities; when experimental factors correlate in training data, networks readily exploit spurious correlations valid only under specific conditions~\cite{geirhos2020}, obscuring the model's decision criteria and impeding independent verification.

We address this tension with differentiable feature networks, using physical knowledge to constrain the functional form and search space of feature extraction while delegating specific measurement choices to data. We generalize the classical pipeline to
\[
x \xrightarrow{\;\Phi_{a,\theta}\;} z \xrightarrow{\;g_\phi\;} \hat{y},
\]
where $a$ denotes the discrete selection and composition of feature-extraction operators and $\theta$ denotes bounded continuous parameters carrying explicit physical meaning. We organize frequency-band selection, time-window selection, intensity transformation, reference construction, and physical-quantity estimation into a Differentiable Physical Front-end (DPF): candidate operator compositions are selected through cross-condition validation within the training data, while continuous parameters are jointly optimized with the downstream predictor under physical bounds using only the target labels $y$. After training, the learned parameters retain explicit physical units (e.g., hertz, seconds) and mathematical definitions, enabling researchers to independently recompute every readout directly from raw signals and to probe model behavior through controlled interventions, turning the feature-extraction process itself into an object of experimental study.

We evaluate this framework on two acoustic measurement systems characterized by coupled physical factors (Fig.~\ref{fig:overview}). The first identifies steel-plate thickness from transient acoustic signals excited by a light flash: because flexural resonance frequencies couple plate thickness with planar shape, we instead learn thickness cues from multi-band response intensity and decay, evaluating generalization on unseen plate shapes. The second identifies the number of sides of a rotating prism from its periodic modulation of an acoustic tone: because the modulation frequency couples side count with rotation speed, we estimate a rotation-frequency reference directly from the recording without tachometer measurements, extract order-domain features, and evaluate generalization at unseen rotation speeds. On the four-class steel-plate task, DPF achieves 89.95\% cell-balanced recall on unseen shapes, outperforming resonance-peak features (55.17\%), a same-input spectrogram convolutional neural network (51.65\%), and a handcrafted seven-fixed-band decay baseline (84.88\%). On the eight-class rotating-prism task, DPF achieves 97.13\% accuracy at unseen rotation speeds, substantially outperforming a 306-feature handcrafted system (66.41\%) and performing on par with a matched-budget convolutional network trained on frozen physical spectra (96.26\%) while retaining full physical interpretability. Transplanting the same rotation-frequency estimation and order-domain measurement rules into a classical signal-processing pipeline likewise reaches 96.87\%, demonstrating that the constructed measurement rules transfer cleanly across predictive model families.

Explicitly defined physical representations also allow us to work backward from model predictions to interrogate the physical properties of the signals themselves. In the steel-plate experiments, controlled readout interventions reveal the key role of decay contrast between adjacent frequency bands: holding the mean decay slope of bands 3 and 4 fixed while shrinking their slope difference halfway toward the training mean increases the rate at which 0.8\mm{} plates are misclassified as 1.0\mm{} by 14.12\pp. Moreover, substituting a kernel support vector machine for the downstream classifier brings generic statistical summaries and explicit decay-slope readouts into near-exact parity. Returning to the measured acoustic signals reveals that when log-power decays approximately linearly within the measurement window, its standard deviation is linked to the decay-slope magnitude through the window timescale, showing that mathematically distinct features can preserve the same physical information within a given physical regime.

The main contributions of this work are threefold:
\begin{enumerate}
    \item \textbf{Differentiable feature networks.} We construct the Differentiable Physical Front-end (DPF) to translate physics-guided measurement concepts into a selectable, optimizable mapping $\Phi_{a,\theta}$ that learns concrete measurement configurations from target labels alone while strictly preserving the physical definitions of intermediate readouts.
    \item \textbf{Systematic validation across two distinct coupling regimes.} Through cross-condition evaluations on unseen steel-plate shapes and unseen prism rotation speeds, we benchmark DPF against handcrafted features, classical signal-processing pipelines, and end-to-end neural networks, and quantify the contribution of each design factor via structure selection and parameter ablations.
    \item \textbf{Mechanistic and signal-level insights from learned physical representations.} Through independent recomputation, controlled readout interventions, classifier substitution, and raw-signal analysis, we elucidate the role of cross-band decay contrast in thickness identification, distill transferable measurement strategies, and establish the mathematical link between statistical summaries and physical decay rates.
\end{enumerate}

\section{Related Work}
\label{sec:related}

Conceptually, our framework relates closely to differentiable signal processing and learnable front-ends. In audio and general signal processing, prior studies have parameterized filterbanks, time--frequency transforms, or signal-synthesis operators as neural network front-ends, optimizing extraction parameters jointly with downstream networks via backpropagation~\cite{ravanelli2018speaker, engel2020ddsp, zeghidour2021leaf}. While these works establish the utility of embedding structured signal-processing operators in end-to-end gradient optimization, their front-ends are typically designed for generic acoustic or perceptual tasks rather than targeted modeling of a specific physical system. By contrast, our DPF starts directly from physical analysis of the measurement system, assembling physics-guided feature-extraction directions into a differentiable front-end so that optimization remains strictly confined to an operator space with explicit physical meaning.

A second major thread in computational physics embeds physical priors into machine learning models through governing-equation soft constraints, as in physics-informed neural networks (PINNs)~\cite{raissi2019physics, karniadakis2021physics}, or by incorporating numerical solvers into differentiable simulation graphs~\cite{holl2020learning}. Such approaches typically rely on explicit partial differential equations or high-fidelity forward physical models, which are often unavailable or difficult to specify accurately for noisy, complex real-world experimental recordings. Rather than solving governing equations explicitly, our method requires no complete forward physical model; it relies solely on the feature-extraction directions suggested by physical analysis to build a differentiable front-end whose optimal processing parameters are then adapted directly from data.

More broadly, our work connects to interpretable machine learning for scientific discovery. Two broad approaches are common. The first applies post-hoc attribution and feature-probing methods to trained black-box networks~\cite{lundberg2017unified, selvaraju2017grad}, whose explanations are often non-unique and lack strict physical correspondence~\cite{rudin2019stop}. The second uses intrinsically interpretable architectures such as concept bottleneck models or symbolic regression~\cite{koh2020concept, brunton2016discovering, udrescu2020ai}, which frequently demand auxiliary concept annotations or face optimization hurdles when applied directly to raw, high-dimensional, noisy experimental signals. Here, we build physical interpretability directly into the forward computation path by coupling structured differentiable physical operators with a capacity-constrained downstream classifier. This architecture supports end-to-end optimization from raw observations while ensuring that the converged front-end configuration serves as an explicit, physically verifiable representation.

\section{Differentiable Feature Networks}
\label{sec:method}

\begin{figure}[t]
\centering
\includegraphics[width=\linewidth]{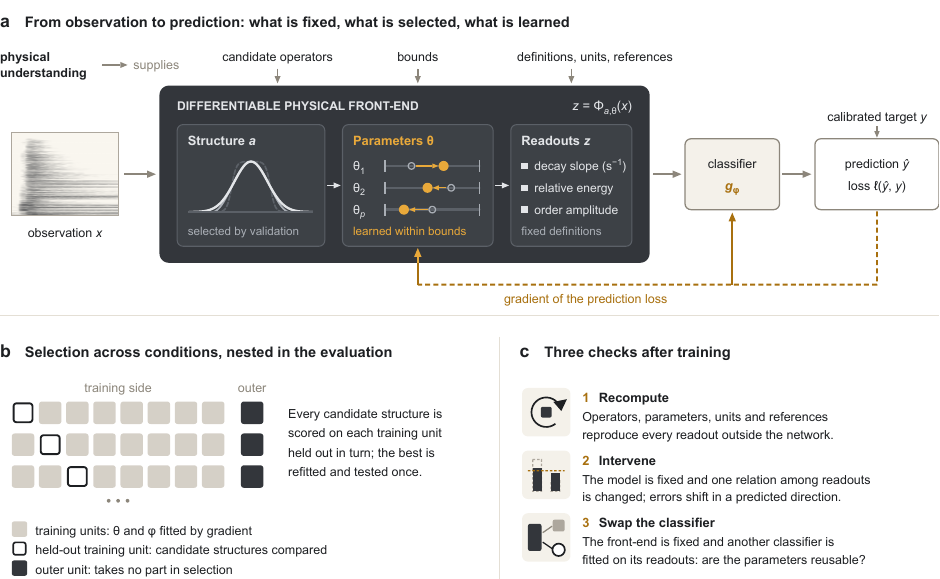}
\caption{Construction and verification of the Differentiable Physical Front-end (DPF). (a)~Physical understanding supplies candidate operators, parameter bounds, and readout definitions. Within the front-end, the discrete structure is chosen via cross-condition validation, continuous parameters (gold) are learned within physical bounds, readouts retain fixed definitions, and gradients of the predictive loss flow jointly to front-end parameters and the classifier. (b)~Cross-condition structure selection is nested inside the evaluation protocol: candidate structures are compared across held-out training groups, while the outer test group never participates in selection. (c)~Because readouts are explicitly defined, three post-training verifications can be performed: independent recomputation, controlled intervention, and classifier substitution.}
\label{fig:overview}
\end{figure}

This section formalizes differentiable feature networks independently of any specific experimental apparatus. Figure~\ref{fig:overview} summarizes how physical priors enter the model, how physical readouts are composed from operators, how discrete structures and continuous parameters are determined, and which independent post-training verifications can be conducted on the resulting intermediate representations.

\subsection{Observation Conditions and Two-Stage Mapping Architecture}
\label{sec:problem}

In a physical experiment, the raw observational signal recorded by a sensor is jointly determined by the target physical property, the experimental condition, and environmental perturbations:
\begin{equation}
x = F(y, s, \eta),
\end{equation}
where $y$ denotes the independently calibrated target physical property, $s$ denotes an experimental condition that also alters the signal waveform (such as specimen geometry or rotation speed), and $\eta$ aggregates nuisance factors including gain fluctuations and background noise. This notation serves solely to characterize the sources of signal variation; our method does not require an analytical closed-form expression for the forward map $F$.

When the target property $y$ and the experimental condition $s$ jointly modulate the signal, a single physical readout $q$ can suffer from observational ambiguity: if there exist two observations $x_1, x_2$ satisfying
\begin{equation}
q(x_1) = q(x_2) \quad\text{and}\quad y_1 \neq y_2,
\label{eq:ambiguity}
\end{equation}
such that a shift in $s$ cancels a difference in $y$ along $q$, then any classifier relying solely on $q$ cannot simultaneously predict both observations correctly. Intermediate representations must therefore preserve structured physical information beyond any single coupled readout and retain discriminative power under unseen experimental conditions.

To achieve this, a differentiable feature network explicitly partitions the mapping from raw observations to predictions into two stages:
\begin{equation}
x \;\xrightarrow{\;\Phi_{a,\theta}\;}\; z \;\xrightarrow{\;g_\phi\;}\; \hat{y}.
\label{eq:pipeline}
\end{equation}
This formulation distinguishes four objects. The discrete structure $a$ specifies the choice of candidate operators. The extraction parameters $\theta \in \Theta_a$ are bounded continuous quantities shared across all recordings (such as band center frequencies in hertz or temporal window boundaries in seconds). The physical readouts $z = \Phi_{a,\theta}(x)$ are computed per recording by the front-end, with every component possessing an explicit physical definition, unit, and reference. Finally, the downstream classifier $g_\phi$ is a low-capacity discriminative network that combines these readouts to produce the prediction $\hat{y}$. Throughout training, supervision is provided exclusively for the target property $y$, with no auxiliary supervision on $\theta$ or $z$.

\subsection{Constructing Physical Readouts from Differentiable Operators}
\label{sec:readouts}

Constructing a DPF begins by decomposing a physical measurement into composable differentiable operators. Grounded in the target phenomenon and intrinsic references available within the signal itself (such as an excitation trigger or a carrier spectral line), operators are organized into five functional classes: frequency- or time-domain interval selection, coordinate or reference-frame construction, intensity transformation, physical-quantity estimation, and weighted aggregation across multiple candidates. These operators may be composed in series, executed in parallel, or linked through a shared reference.

The $j$-th branch of the front-end generates its readout via operator composition:
\begin{equation}
z_j = \bigl(O_{j,m}\circ\cdots\circ O_{j,1}\bigr)(x;\theta).
\label{eq:branch}
\end{equation}
A composition path is physically valid only when the coordinate system, physical units, and valid domain of each operator's output match the input requirements of the next. Substituting any operator along the path alters the readout's physical meaning, requiring a corresponding update to its definition and units. For instance, fitting a linear slope to log-power versus time yields a decay rate with units of $\mathrm{s}^{-1}$; replacing the logarithm with another intensity transform turns the same slope operator into the rate of change of the transformed response, which no longer carries those units.

Within each branch, components fall into three categories. First are fixed physics-defining computations that establish the readout's physical meaning and remain untrained, such as weighted least-squares slope estimation. Second are open discrete operators representing plausible alternative realizations in handcrafted design (e.g., band shape or intensity transform), which together define a finite pool of candidate structures. Third are bounded continuous parameters corresponding to quantities that physical theory can only localize roughly (e.g., band center, bandwidth, or analysis-window duration); every parameter resides within a bounded set $\theta \in \Theta_a$ dictated by physical theory, instrument bandwidth, or design constraints. Smooth spectral and temporal weighting windows together with bounded parameterizations ensure continuous differentiability with respect to $\theta$ while preserving the explicit definitions required to trace each readout back to the raw recording. The result is a family of candidate mappings $\Phi_{a,\theta}$ that maintains physically traceable meaning while allowing concrete extraction details to adapt to data.

\subsection{Structure Selection and Joint Parameter Optimization}
\label{sec:selection}

In differentiable feature networks, continuous parameters are learned by gradient optimization whereas discrete front-end structures are selected via cross-condition validation. Given a candidate structure $a$, training solves the end-to-end joint optimization problem
\begin{equation}
\min_{\theta\in\Theta_a,\;\phi}\;\sum_i \ell\bigl(g_\phi(\Phi_{a,\theta}(x_i)),\,y_i\bigr),
\label{eq:objective}
\end{equation}
driven solely by the downstream predictive loss $\ell$, without any auxiliary physical loss on $\theta$ or $z$. Setting the learning rate of $\theta$ to zero yields the frozen regime, in which the front-end remains fixed at its initial parameters while only the downstream classifier trains. Comparing the learned and frozen regimes from identical structures and initializations serves as an explicit diagnostic: it separates the intrinsic sufficiency of the physics-guided extraction rules from the incremental gain contributed by adapting continuous observational parameters.

Discrete structure selection operates over a compact set of compatible operator combinations. Mathematically equivalent configurations are merged prior to selection so that all candidates compete on equal footing without pre-selecting any structure. Structure selection is strictly nested inside cross-condition evaluation: for each outer held-out condition group, we perform inner leave-one-condition-out cross-validation across the remaining training groups, holding out each training group in turn to score every candidate. We then refit the highest-scoring candidate on all outer training groups and evaluate it exactly once on the outer test group. Thus, no outer test group participates in selecting its own structure. In experimental reporting, we present both the aggregate outer-fold performance of per-fold nested selection and the performance obtained by fixing the single most frequently selected configuration across all folds (termed the \emph{selected structure}), which provides a consistent model for all subsequent comparisons and physical analyses. We also report the scores of all candidate structures under the same protocol so that data-driven operator preferences can be inspected directly.

\subsection{Recomputation and Post-Training Verification of Physical Representations}
\label{sec:verification}

Once training concludes, the model retains its explicit operator forms, continuous parameter values, physical units, and reference definitions. This suffices for independent recomputation outside the neural network (our first verification), confirming numerical agreement between each forward-pass readout and its explicit physical formula. Two further verifications examine how the downstream model actually uses these readouts. In controlled intervention, we freeze both the trained front-end and classifier. We apply a targeted perturbation to a specific relationship among selected readouts while holding all remaining readouts and associated invariants fixed. We then check whether prediction errors shift in the hypothesized direction to pinpoint the physical relationships on which the classifier genuinely relies. In classifier substitution, we freeze the trained front-end and fit alternative classifier families to its output readouts, testing whether the learned extraction parameters remain reusable beyond the original downstream network.

These verifications address three distinct questions. Operator construction and independent recomputation establish whether the readouts are well defined. Controlled intervention and classifier substitution reveal whether the classifier relies on a given physical relationship. Model decisions alone cannot tell us why the signal contains that information or what physical mechanism produces it. Answering that question requires independent calibration and direct inspection of the raw measured signals. Section~\ref{sec:systems} specifies the intermediate quantities retained for these verifications in both measurement systems, and Section~\ref{sec:analysis} details the physical conclusions supported by each verification.

\section{Network Construction for Two Physical Measurement Systems}
\label{sec:systems}

We instantiate and evaluate differentiable feature networks on two acoustic measurement tasks. Both infer intrinsic physical properties of a specimen from acoustic recordings under unseen experimental conditions, representing non-contact sensing scenarios of practical engineering value. The first task is steel-plate thickness identification: a light flash excites free vibrations of a steel plate, and its radiated sound is recorded to infer plate thickness across planar shapes unseen during training. Compared with dedicated thickness gauges~\cite{fuse2014} or contact probes, a mechanism relying solely on ordinary flash excitation and acoustic pickup points toward non-contact, non-destructive, in-situ inspection of thickness and wear in metallic components. The second task is rotating-prism side-count identification: a fixed-frequency pure tone is directed toward a rotating regular polygonal prism, and the recorded sound, periodically modulated by the prism's facets, is used to infer the number of sides at unseen rotation speeds without synchronous tachometer signals. Abstracted from periodic acoustic modulation induced by rotating workpieces~\cite{koch2012}, this experiment targets tachometer-free acoustic sensing of fine geometry in moving objects.

Both systems share a fundamental physical obstacle: no single characteristic frequency decouples the target property from the experimental condition. For steel plates, low-order flexural frequencies depend jointly on thickness and planar dimensions, so a thin small plate and a thick large plate can share the same pitch. For rotating prisms, the modulation repetition rate is jointly determined by side count and rotation speed, leaving a single spectral line ambiguous whenever rotation speed is unknown. Sections~\ref{sec:steel} and~\ref{sec:prism} construct the front-end operator pipelines for the two systems, and Section~\ref{sec:structures} defines the ten candidate structures shared across both.

\subsection{Decay and Relative Energy of Steel-Plate Transient Responses}
\label{sec:steel}

In this experiment, plates made of grade 304 stainless steel are supported horizontally on four supports near their corners and illuminated on one face by a xenon flash lamp to excite thermoelastic free flexural vibrations; a microphone records the radiated sound at 44.1\kHz, with each flash constituting one sample. The target thickness takes values $h \in \{0.5, 0.8, 1.0, 1.5\}\mm$, and the experimental condition spans nine planar shapes ranging from $100\times100\mm$ to $280\times130\mm$. Under the simply supported approximation, the fundamental flexural frequency of a thin plate with side lengths $L_1$ and $L_2$ obeys~\cite{leissa1969}
\begin{equation}
f_1 \;\propto\; h\left(L_1^{-2} + L_2^{-2}\right),
\label{eq:pitch}
\end{equation}
quantitatively illustrating the observational ambiguity of Eq.~\eqref{eq:ambiguity} for resonance-frequency readouts.

We therefore shift our observational focus from shape-dependent resonance frequencies to the strength and decay rate of high-frequency responses. The acoustic radiation efficiency of a thin plate rises sharply near and above its coincidence frequency---the frequency at which the flexural-wave phase speed in the plate matches the speed of sound in air~\cite{cremer2005,fahy2007}:
\begin{equation}
f_c \;=\; \frac{c_0^2}{2\pi h}\sqrt{\frac{12\rho\,(1-\nu^2)}{E}} \;\propto\; \frac{1}{h},
\label{eq:coincidence}
\end{equation}
where $c_0$ is the speed of sound in air, and $\rho$, $E$, $\nu$, and $h$ denote the plate's density, Young's modulus, Poisson's ratio, and thickness, respectively. For the four target thicknesses, Eq.~\eqref{eq:coincidence} yields theoretical coincidence frequencies of 25.3, 15.8, 12.6, and 8.4\kHz, with 0.5\mm{} exceeding the 22.05\kHz{} Nyquist limit (material constants and calculation details in Supplementary Note~2). Together with instrument bandwidth, this physical scale constrains the front-end frequency search range to 4.2--21.1\kHz{} (corresponding to coincidence frequencies for plates of thickness 3.0 to 0.6\mm). During front-end learning, this theoretical scale serves solely to set the search bounds; neither thickness nor planar shape is supplied at inference.

Let $P(f,t)$ denote the short-time power spectrum of a peak-normalized recording (1024-point Hann window, 128-sample hop), aligned such that the flash frame of maximum broadband power occurs at $t=0$, and truncated to 52 frames spanning $t=0$ to 148\ms. Band $k$ aggregates spectral power using normalized weights $w_k(f)$ (satisfying $\sum_f w_k(f)=1$) followed by an intensity transform $G$:
\begin{equation}
B_k(t) = \sum_f w_k(f)\,P(f,t), \qquad U_k(t) = G\bigl(B_k(t)\bigr).
\label{eq:band}
\end{equation}
Both the band shape $w$ and the intensity transform $G$ are left to structure selection (Section~\ref{sec:structures}). Each band's center $c_k$, bandwidth $b_k$ (defined for Gaussian bands as the full width at half maximum along the $\log_2$-frequency axis, in octaves), temporal window start $t_{0,k}$, and window duration $T_k$ are learnable. Temporal weights $v_k(t)$ are formed by multiplying two sigmoid edges of 5\ms{} scale, masking to valid frames, and normalizing to unit sum.

Denoting total power in the flash frame by $R = \sum_f P(f,0)$, each band computes two physical readouts:
\begin{equation}
D_k = \frac{\Cov_{v_k}(t, U_k)}{\Var_{v_k}(t)}, \qquad
E_k = \E_{v_k}[U_k] - G(R).
\label{eq:readouts}
\end{equation}
Here $D_k$ is the weighted least-squares slope of $U_k$ with respect to time (negative during decay), and $E_k$ is the band's mean level relative to the flash frame. Four bands yield eight readouts in total. When $G=\log$, $D_k$ is a decay rate in $\mathrm{s}^{-1}$ and $E_k$ is the weighted mean of the log-power ratio $\log(B_k/R)$; for numerical stability, logarithmic configurations apply $G(x)=\log(x+10^{-10})$ uniformly to band and reference powers. Under alternative transforms $G$, $D_k$ and $E_k$ correspond instead to the rate of change and relative level of the transformed response. In this system, extraction parameters are shared across all recordings, so learning directly adjusts the time--frequency loci at which every plate is observed.

\subsection{Rotation-Frequency Estimation and Order-Domain Readouts for Rotating Prisms}
\label{sec:prism}

In the second experiment, a loudspeaker directs a 3\kHz{} pure tone toward a regular $N$-sided prism spinning on a turntable, and a microphone records the acoustic signal modulated by the prism's facets. The target side count takes values $N \in \{3, 4, 5, 6, 7, 8, 10, 12\}$ (one prism per side count), while the experimental condition is the rotation frequency $u$, varied across eight speed settings from 0.40 to 2.52\,Hz. Across six mounting positions, 383 recordings of 14--36\,s duration are collected. The acoustic modulation repetition frequency obeys
\begin{equation}
f \approx N u,
\label{eq:prism}
\end{equation}
so the order $r = f/u$ (frequency normalized by rotation frequency) directly indexes repetitions per revolution. Because $u$ is unknown in practice, harmonics and noise allow multiple candidate rotation frequencies to explain the same spectral line; independently measured rotation speeds are used exclusively for post-hoc calibration and enter neither training nor inference.

The front-end first demodulates each recording at 3\kHz, applies a 180\,Hz low-pass filter, and resamples to 441\,Hz. From a 14\,s complex baseband segment, it constructs three amplitude spectra. On the envelope branch, a learnable carrier-centered frequency response (with adjustable center and bandwidth relative to the 3\kHz{} carrier) filters the complex baseband; the inverse-transformed power is compressed logarithmically (or left uncompressed in the identity control), mean-removed, and Hann-windowed to yield the envelope amplitude spectrum $A_{\mathrm{e}}(f)$. The other two spectra, $A_+(f)$ and $A_-(f)$, are the upper and lower sidebands computed directly from the windowed two-sided complex baseband without passing through the learnable carrier band, retaining frequency-modulation information discarded by the envelope. A common intensity transform $G$ is then applied to all three spectral amplitudes:
\[
L_s(f) = G\bigl(A_s(f)\bigr), \qquad s \in \{\mathrm{e}, +, -\}.
\]
As in the steel-plate system, the band shape and spectral-amplitude transform $G$ are left to structure selection (Section~\ref{sec:structures}); the identity control omits both the logarithmic envelope compression and the spectral transform.

To score rotation-frequency candidates, partial whitening of strength $\gamma$ suppresses slowly varying spectral background and highlights local peaks, yielding whitened spectra $\tilde{L}_s$ (log-frequency grid and moving-average implementation in Supplementary Note~3). Each candidate rotation frequency $u$ specifies a harmonic series at integer multiples $ku$; summing the whitened responses across harmonics and across all three branches measures how consistently candidate $u$ aligns with the observed spectral peaks. Because multiple candidates can remain compatible with the same peak pattern, a harmonic comb~\cite{hermes1988} scores 400 log-spaced candidates between 0.3 and 3\,Hz and converts the scores into softmax weights:
\begin{equation}
H(u) = \sum_{s\in\{\mathrm{e},+,-\}}\;\frac{\sum_{k=1}^{12} a_k\,\tilde{L}_s(k u)}{\sum_{k=1}^{12} a_k},
\qquad
\pi_\theta(u\mid x) = \frac{\exp\bigl(H(u)/\tau\bigr)}{\sum_{u'}\exp\bigl(H(u')/\tau\bigr)}.
\label{eq:comb}
\end{equation}

For every candidate rotation frequency $u$, the front-end returns to the unwhitened transformed spectra $L_s$ and samples all three branches at frequencies $f = ru$ across orders $r \in \{0.5, 1, \dots, 24\}$:
\begin{equation}
z_u^{\mathrm{e}}(r) = L_{\mathrm{e}}(ru) - \overline{L_{\mathrm{e}}(r'u)}, \qquad
z_u^{\pm}(r) = L_{\pm}(ru) - L(0),
\label{eq:orders}
\end{equation}
where the overbar denotes averaging across sampled orders and $L(0)$ is the carrier spectral line under the same spectral-amplitude transform $G$. The envelope readouts capture spectral shape relative to the mean, while the sideband readouts measure modulation strength relative to the carrier. For logarithmic spectral amplitudes, these subtractions cancel common multiplicative gain. Concatenating these 144 readouts forms $z_u$, and class probabilities produced by the downstream classifier at each candidate $u$ are combined by marginalization:
\begin{equation}
p(y\mid x) = \sum_{u}\pi_\theta(u\mid x)\,p_\phi(y\mid z_u).
\label{eq:marginal}
\end{equation}
While classification marginalizes over all candidate rotation frequencies, independent calibration requires a single point estimate. We therefore locate the highest-scoring candidate $j^* = \arg\max_j H(u_j)$, renormalize the softmax weights over its local neighborhood $j_m = \operatorname{clip}(j^*+m, 1, 400)$ for $m = -6, \dots, 6$, and compute the local weighted geometric mean (used exclusively for post-hoc calibration and never passed to the classifier):
\[
\hat{u}=\exp\!\left(\sum_{m=-6}^{6}\tilde{\pi}_m\log u_{j_m}\right),
\qquad
\tilde{\pi}_m=\frac{\exp\bigl(H(u_{j_m})/\tau\bigr)}
{\sum_{\ell=-6}^{6}\exp\bigl(H(u_{j_\ell})/\tau\bigr)}.
\]

All candidate pipelines in this system share the order-domain sampling of Eq.~\eqref{eq:orders} and probability marginalization of Eq.~\eqref{eq:marginal}, leaving the carrier-band shape and spectral-amplitude transform to Section~\ref{sec:structures}. Sixteen continuous parameters are trainable: carrier-band center and width, 12 comb-tooth weights $a_k$, temperature $\tau$, and whitening strength $\gamma$ (bounds and initializations in Supplementary Table~S2). During training, randomly time-stretched segments are sampled to emulate unrecorded rotation speeds. Because the front-end dynamically estimates a per-recording rotation-frequency reference even when these shared parameters are frozen, our experiments explicitly separate the value of the fixed measurement rules from the incremental gain of parameter learning.

\subsection{Shared Operators and Candidate Structures}
\label{sec:structures}

\begin{figure}[!t]
\centering
\includegraphics[width=\linewidth]{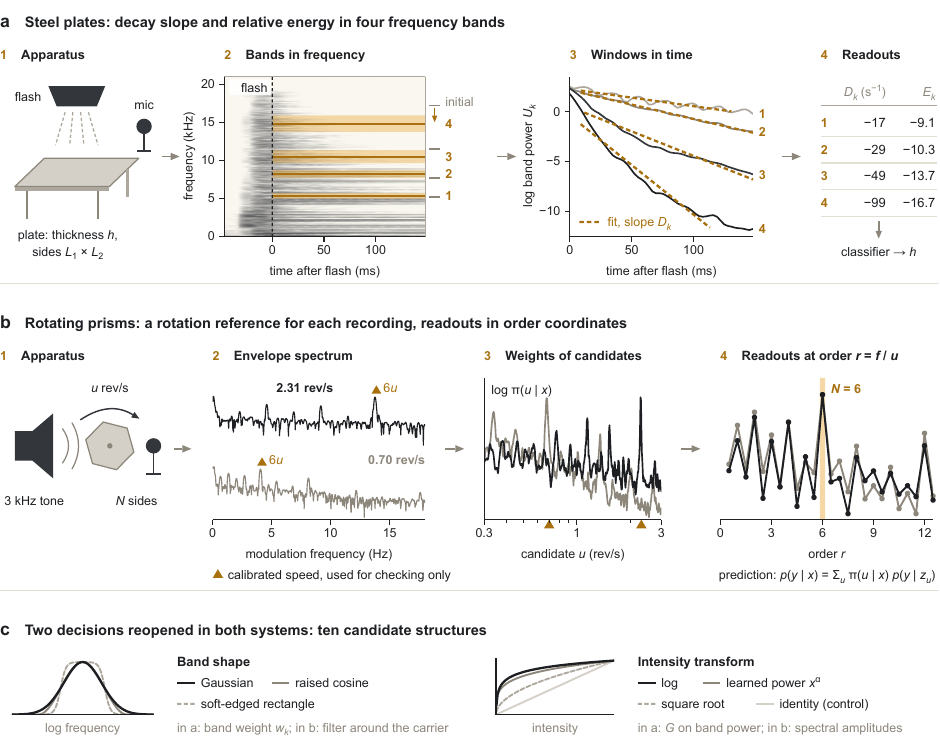}
\caption{Feature-extraction pathways computed on measured recordings for both systems. Each system instantiates all five operator classes from Section~\ref{sec:readouts}. (a)~Steel-plate system: four frequency bands and flash-referenced time windows are selected, transformed in intensity, and concatenated into per-band decay slopes and relative energies. Shown is a single flash on a 1.0\mm{} plate when the $150\times150\mm$ shape is held out; gold marks learned bands, gray ticks indicate the initial grid, and dashed lines show weighted least-squares slope fits over the learned windows. (b)~Rotating-prism system: a carrier band is selected, orders are defined relative to each candidate rotation frequency, envelope and sideband spectral amplitudes are transformed, and class probabilities are marginalized across candidates. Shown is a hexagonal prism at two speeds: the $6\times$ spectral line shifts with speed~(2), log weights over the 400 candidates peak at the calibrated speed~(3), and envelope readouts evaluated at the highest-probability candidate align at order~6~(4). (c)~The two undecided operators shared across both systems, yielding the ten candidate structures in Table~\ref{tab:structures}.}
\label{fig:systems}
\end{figure}

Both systems leave the same two discrete operators (band shape and intensity transform) to data-driven selection. Band shape governs how neighboring frequencies contribute to a readout, taking three forms: Gaussian, raised cosine (with matched center and full width at half maximum), or soft-edged rectangular. Intensity transform governs how amplitude contrasts are represented, taking three forms: logarithmic, square-root, or a learnable power law $x^\alpha$ (with $\alpha \in [0.1, 1]$ initialized at 0.5). Crossing these choices yields nine structures; adding a Gaussian band paired with the identity transform as an overall control gives ten candidate structures in total (Table~\ref{tab:structures}, Fig.~\ref{fig:systems}c). In the steel-plate system, the selected transform acts uniformly on both band power and the flash reference in Eqs.~\eqref{eq:band} and~\eqref{eq:readouts}. In the rotating-prism system, candidate structures vary the carrier-band shape and the spectral-amplitude transform: the square-root and power-law variants retain logarithmic compression on the envelope, whereas the identity control removes both compressions simultaneously.

\begin{table}[t]
\centering
\caption{The ten candidate structures. Each cell corresponds to one pairing of band shape and intensity transform.}
\label{tab:structures}
\small
\begin{tabular}{lcccc}
\toprule
Band shape & Logarithmic & Square root & Learnable power & Identity\\
\midrule
Gaussian & \checkmark & \checkmark & \checkmark & Control\\
Raised cosine & \checkmark & \checkmark & \checkmark & -- \\
Soft-edged rectangular & \checkmark & \checkmark & \checkmark & -- \\
\bottomrule
\end{tabular}
\end{table}

All ten candidates are treated symmetrically under identical training and evaluation protocols; the combination most frequently chosen on the training side (Gaussian band with logarithmic transform) is designated the selected structure (Section~\ref{sec:nested}). In the steel-plate selected structure, the four bands comprise 16 continuous parameters: band centers are bounded within 4.2--21.1\kHz{} and initialized on a geometric grid at 5.15, 7.70, 11.52, and 17.23\kHz; bandwidths are bounded between one-sixth and one-third octave (initialized at one-quarter octave); window starts are bounded within 1--300\ms{} (initialized at 10\ms); and window durations are bounded within 10\ms{} to 1\,s (initialized at 200\ms). The downstream classifier consists of a batch-normalization layer followed by a multilayer perceptron (MLP) with two 64-unit hidden layers.

Our full comparison spans both learned and frozen regimes for all ten structures. In nested structure selection (detailed in Section~\ref{sec:protocol}), we exclude the identity control and merge the frozen power-law configuration (whose exponent remains fixed at 0.5) with the frozen square-root configuration, yielding 15 candidates (9 learned and 6 frozen); ties are broken in favor of frozen configurations by a predetermined rule.

\section{Experimental Evaluation}
\label{sec:experiments}

This section evaluates our method along three dimensions: cross-condition recognition performance of the complete system, incremental gains from parameter learning, and the contribution of the explicit physical readout definitions themselves. We first establish the datasets and evaluation protocol, then proceed from system-level benchmarks to structure selection, parameter ablations, and readout-definition substitutions.

\subsection{Training and Evaluation Protocol}
\label{sec:protocol}

We assess cross-condition generalization via leave-one-condition-out cross-validation on both acoustic datasets. The steel-plate dataset comprises 1,965 single-flash segments drawn from 108 recordings across four thicknesses and nine planar shapes; evaluation uses nine-fold leave-one-shape-out cross-validation, training on eight shapes and testing on the held-out ninth. Because sample counts vary across shape--thickness cells, we report cell-balanced recall: for each random seed, recall is computed separately on all 36 cells ($9\text{ shapes} \times 4\text{ thicknesses}$) and averaged with equal weight. The rotating-prism dataset comprises 383 recordings spanning eight side counts (one prism each) and eight rotation speeds; evaluation uses eight-fold leave-one-speed-out cross-validation, pooling all held-out test recordings to compute overall accuracy.

All candidate-structure comparisons and nested selections use the AdamW optimizer~\cite{loshchilov2019} with a one-cycle learning-rate schedule~\cite{smith2019} for 40 epochs at batch size 32, reporting final-epoch results without selecting checkpoints or epochs on the test set. Peak learning rates are $3\times10^{-3}$ for the classifier and $10^{-3}$ (learned) or $0$ (frozen) for front-end parameters. For the main rotating-prism system comparison and front-end learning-rate sensitivity check (Supplementary Table~S1), the selected structure is additionally evaluated at 120 epochs to match the training budget of the 120-epoch physical-spectrum CNN, retaining the default $10^{-3}$ front-end learning rate for the primary result. During training only, steel-plate spectrograms are augmented with a random noise floor 25--70\,dB below the flash frame and random spectral tilt within $\pm3$\,dB per octave, while prism segments undergo random time stretching; no perturbations are applied at test time. Unless stated otherwise, results are averaged over three random seeds (42, 7, and 123).

To select the discrete front-end structure without touching outer test conditions, we nest structure selection inside the outer leave-one-condition-out loop using fixed seed 42. For the steel-plate task (nine shapes), each outer fold holds out one shape for testing; within the remaining eight training shapes, an inner eight-fold leave-one-shape-out cross-validation (training on seven shapes, validating on one) scores all 15 candidate configurations across the 8 validation shapes (32 cells). The top-scoring inner candidate is then refit on all eight training shapes and evaluated once on the held-out outer shape. The rotating-prism task follows the identical scheme across its eight rotation speeds (seven-fold inner cross-validation across the seven training speeds). Aggregating test predictions from each outer fold's independently chosen configuration yields the per-fold nested selection result in Section~\ref{sec:nested}, whereas fixing the single structure chosen most often across outer folds yields the selected structure used throughout our main benchmarks and physical analyses.

We quantify uncertainty across held-out experimental conditions, using plate shapes for steel plates and rotation speeds for rotating prisms. Details of the bootstrap confidence intervals and Holm-corrected tests~\cite{holm1979} are provided in Supplementary Note~1.

\subsection{Handcrafted Features, Black-Box Models, and Differentiable Front-Ends}
\label{sec:systems-comparison}

Tables~\ref{tab:steel} and~\ref{tab:prism} compare the selected-structure DPF against handcrafted feature pipelines and end-to-end black-box baselines.

\subsubsection{Thickness Identification on Unseen Steel-Plate Shapes}

\begin{table}[t]
\centering
\caption{\textbf{Steel plate, unseen shapes.} Cell-balanced recall and per-thickness recall (\%). DPF uses the selected structure (Gaussian bands with logarithmic power). Fixed-feature systems are fit once; all other systems are averaged over three random seeds.}
\label{tab:steel}
\small
\begin{tabular}{llrrrrr}
\toprule
System & Front-end & Recall & 0.5\mm & 0.8\mm & 1.0\mm & 1.5\mm \\
\midrule
Resonance-peak features & Fixed & 55.17 & 72.49 & 51.28 & 37.16 & 59.74 \\
Seven fixed bands, slope \& energy & Fixed & 84.88 & 96.19 & 86.01 & 67.05 & 90.27 \\
\midrule
Spectrogram CNN, same input & None & 51.65 & 84.68 & 44.03 & 12.42 & 65.45 \\
SincNet-style waveform front-end & Learned & 52.83 & 65.17 & 69.59 & 26.97 & 49.57 \\
LEAF-style waveform front-end & Learned & 65.75 & 81.76 & 64.24 & 34.44 & 82.57 \\
\midrule
DPF & Frozen & 85.32 & 98.16 & 78.39 & 77.62 & 87.11 \\
DPF & Learned & \textbf{89.95} & 97.44 & 84.44 & 85.67 & 92.26 \\
\bottomrule
\end{tabular}
\end{table}

Table~\ref{tab:steel} first benchmarks two handcrafted baselines. Resonance-peak features adapted from conventional acoustic thickness gauging~\cite{cherng1996} reach only 55.17\% recall, consistent with Eq.~\eqref{eq:pitch}: flexural resonance frequencies shift sharply across planar shapes and fail to generalize. The second handcrafted baseline directly implements the physical measurement concept of Section~\ref{sec:steel}: seven uniform one-third-octave Gaussian bands spaced at one-third-octave intervals from 5.0 to 20.2\kHz{} extract log-power decay slopes and relative energies within a fixed window starting 10\ms{} post-flash with a 200\ms{} nominal duration, paired with a classical classifier chosen solely on training shapes. Using these 14 physical readouts, this baseline attains 84.88\% recall. By comparison, the learned-parameter DPF achieves 89.95\% using only four adaptive bands (8 readouts)---a gain of 5.07\pp{} (winning on 7 of 9 shapes). Broken down by thickness, DPF delivers an 18.62\pp{} improvement on the 1.0\mm{} class, the most challenging for the seven-band baseline (85.67\% vs.\ 67.05\%), while also improving recall on 0.5\mm{} and 1.5\mm{} plates and remaining closely comparable on 0.8\mm{} (84.44\% vs.\ 86.01\%).

End-to-end neural networks lacking these physical measurement principles lag far behind. A convolutional network (CNN) given identical spectrogram inputs and training augmentations achieves only 51.65\% recall, 38.30\pp{} below DPF (losing on all nine shapes). SincNet-style and LEAF-style learnable waveform front-ends fit training shapes nearly perfectly yet drop to 52.83\% and 65.75\% on unseen shapes. Residual errors of DPF remain physically ordered: even in the most challenging cell (the 1.0\mm{}, $150\times100\mm$ plate, 54.37\% recall), misclassifications concentrate on the adjacent 0.8\mm{} and 1.5\mm{} classes rather than distant thicknesses.

\subsubsection{Side-Count Identification at Unseen Rotation Speeds}

\begin{table}[t]
\centering
\caption{\textbf{Rotating prism, unseen rotation speeds.} Accuracy (\%) and 95\% intervals computed across speed settings. No system receives measured rotation speeds. The 306-feature baseline is averaged over three seeds; each order-tracking pipeline produces one set of predictions.}
\label{tab:prism}
\small
\begin{tabular}{llr}
\toprule
System & Front-end & Accuracy\\
\midrule
306 handcrafted features & Fixed & 66.41 [61.89, 71.29] \\
Tachometer-free order tracking & Fixed & 88.51 [82.81, 93.70] \\
\quad + time-stretching augmentation & Fixed & 92.43 [89.30, 95.56] \\
\quad + DPF harmonic comb \& sidebands & Fixed & 96.87 [93.99, 98.95] \\
\midrule
CNN on DPF-extracted spectra, with stretching, 120 epochs & Fixed spectra & 96.26 [94.01, 98.08] \\
\midrule
DPF (120 epochs) & Frozen & 97.04 [94.69, 99.04] \\
DPF (120 epochs, LR $10^{-3}$) & Learned & \textbf{97.13} [93.73, 99.39] \\
\bottomrule
\end{tabular}
\end{table}

Table~\ref{tab:prism} compares handcrafted features, classical order-tracking pipelines, a matched-budget CNN, and DPF under unknown rotation speeds. At 120 epochs, DPF with its default front-end learning rate ($10^{-3}$) reaches 97.13\% accuracy (97.04\% frozen). This substantially exceeds the accuracy of the 306-feature handcrafted baseline (66.41\%). DPF performs on par with the matched-budget 120-epoch CNN trained on frozen physical spectra (96.26\%) while preserving full order-domain interpretability; this CNN receives the fixed preprocessed envelope and upper/lower sideband gridded spectra directly, without an explicit rotation-frequency reference or candidate-based order alignment (Supplementary Note~4). Both DPF regimes improve over their respective 40-epoch results in Table~\ref{tab:routes} (95.04\% learned, 95.74\% frozen; gains of $+2.09\pp$ and $+1.31\pp$).

More revealingly, Table~\ref{tab:prism} isolates how much of this accuracy originates from the constructed measurement rules themselves (per-recording rotation-frequency reference estimation and order-domain sampling). Conventional tachometer-free order tracking~\cite{fyfe1997}---which estimates a single rotation frequency from the envelope via a harmonic product spectrum and resamples the signal into the order domain---attains 88.51\% without augmentation and rises to 92.43\% with training-time stretching. Retaining time stretching while replacing the harmonic-product-spectrum estimator with DPF's frozen harmonic-comb reference and appending carrier upper- and lower-sideband order features raises accuracy to 96.87\%, matching 120-epoch DPF without adopting DPF's full multi-candidate probabilistic marginalization (implementation details in Supplementary Note~4). Because both additions are transplanted together, this step isolates their combined portability across model families rather than attributing the gain to either rule alone; Section~\ref{sec:swap} examines a complementary form of reuse on the steel-plate task by freezing learned front-end parameters and swapping downstream classifiers.

\subsection{Contributions of Structure Selection and Parameter Learning}
\label{sec:contributions}

\begin{figure}[t]
\centering
\includegraphics[width=\linewidth]{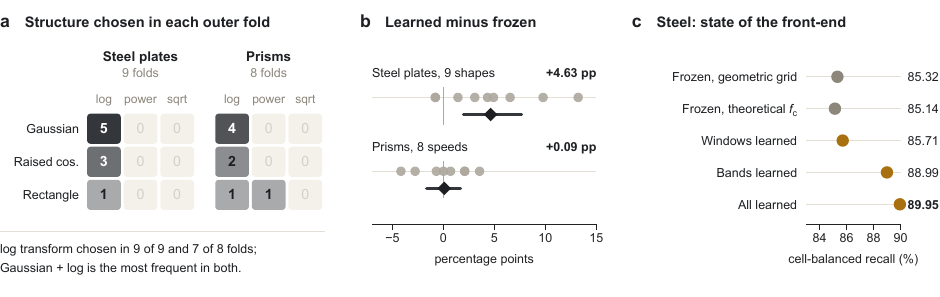}
\caption{\textbf{Candidate structure selection and contributions of parameter learning. a}, Number of outer folds selecting each structure under nested selection; counts pool learned and frozen regimes and include three ties broken by a predetermined rule in the prism task. \textbf{b}, Learned-minus-frozen difference for the selected structure in the primary system comparison (40 epochs on steel plates; 120 epochs at default front-end LR $10^{-3}$ on rotating prisms, matching Tables~\ref{tab:steel} and~\ref{tab:prism}); each point denotes one held-out plate shape or rotation speed, with diamonds and horizontal bars marking means and 95\% intervals. \textbf{c}, Cell-balanced recall across five front-end states on the steel-plate task; gold indicates states with learnable front-end parameters.}
\label{fig:contrib}
\end{figure}

Figure~\ref{fig:contrib} conducts controlled comparisons across three axes: candidate operator sets, front-end learning status, and subsets of trainable parameters. Because discrete structure choice and continuous parameter tuning represent distinct design decisions, we report them separately below.

\subsubsection{Operator Preferences and Outer-Fold Performance of Nested Selection}
\label{sec:nested}

\begin{table}[t]
\centering
\caption{\textbf{All ten candidate structures in both systems (unified 40-epoch protocol).} Cell-balanced recall (\%) for steel plates and accuracy (\%) for rotating prisms. The frozen learnable power fixes its exponent at 0.5 and is therefore identical to the frozen square root. Results for extending the prism selected structure to 120 epochs appear in Table~\ref{tab:prism} (with the five-rate learning-rate sweep provided in Supplementary Table~S1).}
\label{tab:routes}
\small
\begin{tabular}{llrrrr}
\toprule
  &   & \multicolumn{2}{c}{Steel plate} & \multicolumn{2}{c}{Rotating prism}\\
\cmidrule(lr){3-4}\cmidrule(lr){5-6}
Band shape & Transform & Learned & Frozen & Learned & Frozen\\
\midrule
Gaussian (selected) & Logarithmic & 89.95 & 85.32 & 95.04 & 95.74 \\
Raised cosine & Logarithmic & 89.20 & 84.36 & 95.13 & 95.74 \\
Soft-edged rectangular & Logarithmic & 87.13 & 82.97 & 95.04 & 95.82 \\
\midrule
Gaussian & Learnable power & 79.25 & 55.26 & 93.91 & 93.12 \\
Raised cosine & Learnable power & 78.47 & 53.99 & 93.65 & 93.12 \\
Soft-edged rectangular & Learnable power & 73.30 & 51.94 & 94.34 & 93.04 \\
\midrule
Gaussian & Square root & 67.94 & 55.26 & 93.73 & 93.12 \\
Raised cosine & Square root & 68.26 & 53.99 & 93.73 & 93.12 \\
Soft-edged rectangular & Square root & 65.25 & 51.94 & 93.91 & 93.04 \\
\midrule
Gaussian & Identity & 52.16 & 47.83 & 86.60 & 83.55 \\
\bottomrule
\end{tabular}
\end{table}

Table~\ref{tab:routes} reports outer-fold test performance for all ten candidate structures, while Fig.~\ref{fig:contrib}a shows training-side nested selection strictly isolated from outer test groups. The outer-fold comparison demonstrates that the intensity transform exerts a far stronger effect than band shape: in the learned steel-plate regime, logarithmic transformation ranks first regardless of band shape, outperforming learnable power and square-root transforms by 11--22\pp; once logarithmic transformation is chosen, differences across the three band shapes remain within 3\pp{} on steel plates and within 0.1\pp{} on rotating prisms.

Training-side nested selection exhibits a consistent preference: the logarithmic transform is selected in 9/9 outer folds on steel plates and 7/8 outer folds on rotating prisms, whereas band-shape selection varies modestly across folds. Gaussian bands paired with the logarithmic transform are the most frequently selected combination in both tasks (5/9 folds on steel plates and 4/8 on rotating prisms), motivating its role as the selected structure in subsequent analyses. Under the unified 40-epoch protocol (seed~42), fixing this most frequently selected structure in the learned regime (Gaussian bands with logarithmic transform) yields 90.81\% vs.\ 88.62\% for per-fold nested selection across the 15-candidate menu on steel plates, and 95.30\% vs.\ 94.52\% on rotating prisms (on rotating prisms at seed~42 and 40 epochs, the fixed learned and frozen Gaussian--logarithmic configurations achieve the same accuracy, 365/383). Because this fixed structure aggregates selections across all outer folds, we treat the per-fold nested figures (88.62\% and 94.52\%) as outer-fold estimates for the specified candidate set and adopt the fixed structure solely for consistent downstream comparisons and physical analyses. Section~\ref{sec:log} investigates the signal-level reasons behind this consistent preference for logarithmic compression.

\subsubsection{Diagnostic Role and Sources of Gain in Front-End Parameter Learning}
\label{sec:ablation}

\begin{table}[t]
\centering
\caption{\textbf{Learnable extraction parameters in the steel-plate task.} All rows use the selected structure and identical classifier. Differences are referenced to the bottom row, accompanied by 95\% intervals, number of winning shapes, and Holm-corrected $p$-values. The seven-comparison family comprises the four comparisons shown, the full model versus each single-readout group (slope-only and energy-only), and band-only learning versus the frozen geometric grid.}
\label{tab:ablation}
\small
\begin{tabular}{lrl}
\toprule
Front-end state & Recall (\%) & All learned minus row\\
\midrule
Frozen on geometric grid & 85.32 & $+4.63$ [1.96, 7.65], 7/9 shapes, $p=0.078$ \\
Frozen, bands 2--4 at theoretical $f_c$ & 85.14 & $+4.81$ [1.27, 8.93], 8/9 shapes, $p=0.105$ \\
Learn windows, freeze bands & 85.71 & $+4.24$ [1.93, 6.59], 7/9 shapes, $p=0.078$ \\
Learn bands, freeze windows & 88.99 & $+0.96$ [$-0.22$, 2.11], 6/9 shapes, $p=0.195$ \\
Learn all parameters & 89.95 & -- \\
\bottomrule
\end{tabular}
\end{table}


Comparing learned and frozen front-ends from identical structures and initializations serves as an explicit diagnostic, separating cases where gradient adaptation improves over fixed coordinates from cases where fixed measurement rules already operate near a high-accuracy ceiling (Fig.~\ref{fig:contrib}b). On steel plates, unfreezing front-end parameters raises recall by $+4.63\pp$ over the frozen geometric grid (89.95\% vs.\ 85.32\%, winning on 7/9 shapes; Table~\ref{tab:ablation}). Freezing bands 2--4 directly at the theoretical coincidence frequencies of Eq.~\eqref{eq:coincidence} for 1.5, 1.0, and 0.8\mm{} plates yields 85.14\% recall---indistinguishable from the initial geometric grid and 4.81\pp{} below the learned front-end (winning on 8/9 shapes; Table~\ref{tab:ablation}). Physical theory thus delimits the relevant spectral domain without pinpointing optimal sampling loci, a gap bridged primarily by adapting band centers and widths: optimizing bands alone reaches 88.99\% (within 0.96\pp{} of full learning), whereas optimizing temporal windows alone remains at 85.71\% (comparing all five states side by side in Table~\ref{tab:ablation} accounts for band--window interactions).

On rotating prisms, by contrast, per-recording dynamic rotation-frequency estimation and fixed order-domain rules already reach high accuracy in the frozen regime: 95.74\% vs.\ 95.04\% learned at 40 epochs (difference $-0.70\pp$; Table~\ref{tab:routes}), and 97.04\% vs.\ 97.13\% learned at 120 epochs (difference $+0.09\pp$; Table~\ref{tab:prism} and Fig.~\ref{fig:contrib}b). Across a five-point front-end peak learning-rate sweep from $10^{-4}$ to $10^{-2}$ at 120 epochs, accuracy remains closely clustered around the frozen baseline (96.69\%--97.30\%, speed-paired differences $-0.35$ to $+0.26\pp$; full results, 95\% intervals, and Holm-corrected tests in Supplementary Table~S1), showing no consistent gain over the frozen front-end. At this accuracy level, the fixed dynamic-reference and order-domain rules appear sufficient without shared-parameter tuning. Section~\ref{sec:layout} further inspects the converged steel-plate band layout and the independent calibration accuracy of prism rotation-frequency estimation.

\subsection{Complementarity and Equal-Dimension Substitution of Steel-Plate Readouts}
\label{sec:substitution}

Focusing on the steel-plate physical readouts, we pose two further questions: first, are both decay slopes and relative energies indispensable? Second, must the readouts take their explicit physical form? Addressing the first question, retraining the selected structure using decay slopes alone or relative energies alone drops recall sharply to 67.70\% and 49.73\%, well below the combined 89.95\%. Even an oracle post-hoc union of the two single-group models (scoring a sample correct whenever either model succeeds) reaches only 79.25\%, still 10.70\pp{} below the joint model. The two readout families therefore provide strong complementarity in resolving plate thickness.

Addressing the second question, we preserve the four bands, window parameterization, initialization, eight-dimensional output size, and classifier architecture identically, replacing decay slope and relative energy only with the weighted standard deviation and weighted mean of $U_k$ over the same time window. Under the identical training protocol, the explicit physical readouts outperform this equal-dimension statistical substitute by 3.32\pp{} (89.95\% vs.\ 86.63\%, winning on 8 of 9 shapes with 1 tie). Because this substitution simultaneously alters both the slope operator and the flash-frame reference $G(R)$, Sections~\ref{sec:intervention} and~\ref{sec:swap} fix the trained model to probe direct reliance on decay-slope contrasts and test how this advantage behaves across alternative classifier families.

\section{Physical Analysis of Learned Representations}
\label{sec:analysis}

Because every intermediate readout of DPF is defined by explicit operators and bounded physical parameters, the cross-condition accuracy established in Section~\ref{sec:experiments} serves as a starting point for physical interrogation rather than an endpoint. We structure this analysis around three progressive questions: first, why data favor specific operators and how the learned parameter layouts and rotation-reference estimates behave against independent physical benchmarks (Sections~\ref{sec:log}--\ref{sec:layout}); second, which readout relationships the downstream classifier actively exploits, and how that reliance shifts under alternative classifiers and feature definitions (Sections~\ref{sec:contrast}--\ref{sec:std}); and third, what refined, independently recomputable measurement models emerge for the two acoustic systems (Section~\ref{sec:models}).

\subsection{Mechanism of the Logarithmic Transform: Decay Linearization and Gain Invariance}
\label{sec:log}

Nested selection picks the logarithmic transform in 9/9 steel-plate folds and 7/8 prism folds (Fig.~\ref{fig:contrib}a), and outer-fold comparisons place it first in both systems (Table~\ref{tab:routes}). Although both systems converge on the same operator, the logarithmic transform fulfills distinct physical roles in each.

In the steel-plate system, an ideal logarithmic transform provides two key properties simultaneously. First, when band power decays approximately exponentially as $B(t) = B_0 e^{-\lambda t}$, taking the logarithm yields $\log B(t) = \log B_0 - \lambda t$, so the linear slope of Eq.~\eqref{eq:readouts} equals $-\lambda$ over any window and decouples completely from initial excitation amplitude $B_0$. Under a power-law transform, by contrast, the slope scales with $B_0^\alpha$, confounding decay rate with response amplitude. Second, even after peak normalization, variations in flash intensity or band energy share introduce segment-to-segment scale fluctuations; in log relative energy, any common gain factor $c$ cancels exactly upon subtraction: $\log(cB) - \log(cR) = \log B - \log R$.

Both properties are directly verifiable on measured recordings. We fixed each fold's learned bands and windows and refitted straight lines in time for all four intensity transforms. For the learnable power transform, we used the shared exponent trained for each fold and seed. The weighted coefficient of determination $R^2$ is 0.854 for the logarithmic transform, 0.790 for the learnable power, 0.684 for the square root, and 0.527 for the identity transform. The logarithmic transform exceeds the learnable power by 0.064 (from unrounded means). The ranking is unchanged under the frozen layout. This linearization holds broadly across the dataset: comparing four-band mean $R^2$ across all 5,895 segment--seed pairs (1,965 segments $\times$ 3 seeds), the logarithmic transform outperforms the learnable power on 5,289 pairs, with 606 pairs better fit by a power law (0 ties), reflecting a population-level physical regime rather than a strict pointwise law. In a gain-robustness test applying a uniform $+12$\,dB boost to both spectrum and flash reference, logarithmic readouts drift on average by less than $10^{-6}$ of their training standard deviations, whereas learnable-power slopes and energies drift on average by 1.2 and 7.6 standard deviations, and untransformed power readouts drift by 10 and 41 standard deviations.

In the rotating-prism system, the logarithm acts on spectral amplitudes so that the differences in Eq.~\eqref{eq:orders} likewise cancel common recording gain. In Table~\ref{tab:routes}, the square-root and learnable-power structures remain within roughly 1\pp{} of the logarithmic structure because both retain logarithmic compression on the envelope; removing both compressions simultaneously in the identity control drops accuracy sharply to 86.60\% (83.55\% frozen), highlighting the importance of logarithmic compression for prism signals. Notably, amplitude compression and cross-speed alignment operate orthogonally: because $\log f = \log N + \log u$ still shifts with the unknown rotation frequency $u$, speed normalization is handled strictly by the order coordinate $r = f/u$, while logarithmic compression isolates recording-gain invariance. This clean separation of physical roles accounts for the consistent data-driven preference for the logarithmic transform.

\subsection{Recomputation, Parameter Layout, and Calibration of the Rotation Reference}
\label{sec:layout}

Independent offline recomputation confirms exact mathematical fidelity of the learned front-end: across all 27 steel-plate fits (nine held-out shapes $\times$ three seeds), replaying raw recordings with the saved extraction parameters reproduces all eight readouts of the learned Gaussian--logarithmic front-end, agreeing with an independent double-precision calculation from each fold's band power and flash reference to within $2.56\times10^{-5}$. Having verified that the network's intermediate outputs match their explicit physical formulas, we examine the converged time--frequency sampling layout for steel plates and the independent rotation-frequency calibration for rotating prisms.

\subsubsection{Band Migration and Effective Timescale in Steel Plates}

Across the 27 fits, the four band centers migrate consistently from the initial geometric grid (5.15, 7.70, 11.52, and 17.23\kHz) to medians of 5.37, 8.20, 10.44, and 14.62\kHz{} with minimal cross-fit dispersion, while bandwidths narrow from 0.25 octaves to 0.18--0.24 octaves. For temporal windows, the four nominal durations converge to medians of 130, 213, 189, and 108\ms, several of which extend past the 148\ms{} recording truncation cutoff. Consequently, the effective measurement span is governed not by nominal window duration but by the masked temporal weights $v_k(t)$, whose effective timescale, measured by the weighted standard deviation $\sigma_{v_k}(t)$, averages 38\ms. These band positions and effective timescales underpin the contrast analysis in Section~\ref{sec:contrast} and the slope-conversion analysis in Section~\ref{sec:std}.

\subsubsection{Independent Calibration of Prism Rotation-Frequency Estimation}

\begin{table}[t]
\centering
\caption{\textbf{Rotation-frequency estimation and side-count accuracy by held-out speed on rotating prisms.} Reported are the percentage of recordings whose point estimate $\hat{u}$ satisfies $\lvert\log(\hat{u}/u_{\mathrm{ref}})\rvert < 0.05$ (where $u_{\mathrm{ref}}$ is the calibrated rotation frequency for that speed setting) and the percentage with correctly identified side counts. Results are for the 120-epoch learned DPF (LR $10^{-3}$), ordered from slowest to fastest speed.}
\label{tab:rotation}
\small
\setlength{\tabcolsep}{4.5pt}
\begin{tabular}{lrrrrrrrrr}
\toprule
Held-out speed & 1 & 2 & 3 & 4 & 5 & 6 & 7 & 8 & All\\
\midrule
Rotation estimate within tolerance & 33.3 & 64.6 & 83.3 & 83.3 & 95.0 & 91.7 & 100.0 & 83.3 & 79.3 \\
Side count correct & 86.1 & 96.5 & 97.9 & 99.3 & 100.0 & 100.0 & 97.2 & 100.0 & 97.1 \\
\bottomrule
\end{tabular}
\end{table}

Benchmarking the front-end's point estimate $\hat{u}$ against the post-hoc calibrated rotation speed $u_{\mathrm{ref}}$ (which enters neither training nor inference) uncovers a counter-intuitive dissociation: accurate side-count identification does not require exact single-mode lock-on to the rotation frequency (Table~\ref{tab:rotation}). Under the 120-epoch learned regime, overall side-count accuracy reaches 97.1\% even though only 79.3\% of recordings place $\hat{u}$ within $\pm5\%$ of $u_{\mathrm{ref}}$ (77.6\% under the matched 120-epoch frozen regime). This decoupling is sharpest at the slowest speed setting, where 86.1\% of recordings yield the correct side count despite only 33.3\% hitting the calibrated rotation speed within tolerance. Two architectural mechanisms account for this robustness: first, marginalization in Eq.~\eqref{eq:marginal} propagates uncertainty across the full candidate distribution rather than committing to a brittle point estimate; second, even when the harmonic comb locks onto twice the true rotation frequency, half-order sampling still captures the target facet-modulation line at order $N/2$.

Controlled synthetic diagnostics isolate this harmonic-ambiguity mechanism directly: on a 12-harmonic waveform with a 1\,Hz fundamental, adding strong noise or retaining only even harmonics causes the top-scoring candidate to lock onto 2\,Hz, driving total candidate weight within $\pm5\%$ of the true fundamental below 1\%. Because accurate classification can coexist with harmonic mislocking, rotation-reference calibration accuracy and side-count classification accuracy quantify distinct physical properties and should be reported separately.

\subsection{Classifier Reliance on Cross-Band Contrast and Band-Placement Geometry}
\label{sec:contrast}

\begin{figure}[t]
\centering
\includegraphics[width=\linewidth]{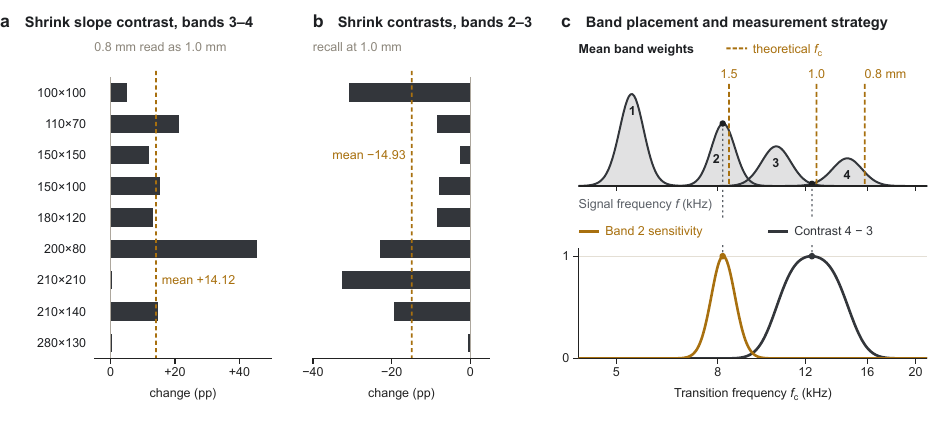}
\caption{\textbf{Cross-band contrast in classification and measurement geometry of band placement. a}, Change in the rate at which 0.8\mm{} plates are classified as 1.0\mm{} across held-out shapes when shrinking the slope difference between bands 3 and 4. \textbf{b}, Change in 1.0\mm{} recall when shrinking both slope and energy contrasts between bands 2 and 3. Dashed lines mark cross-shape means. \textbf{c}, Band layout: top panel shows normalized band weights averaged over 27 fits alongside theoretical coincidence frequencies; bottom panel shows responses to an ideal step transition as the transition frequency sweeps across the same axis. Band~2's sensitivity to small frequency shifts peaks at its center, whereas the band-4-minus-band-3 contrast attains a broad flat-topped maximum near their weight crossover. Curves in the bottom panel are individually normalized to their maxima.}
\label{fig:intervention}
\end{figure}

Given that physical parameters converge to stable loci, two immediate questions follow: does the downstream classifier genuinely exploit relationships between these bands, and why do the learned bands settle near these specific frequencies (Fig.~\ref{fig:intervention})?

\subsubsection{Controlled Contrast Interventions and Directional Misclassification}
\label{sec:intervention}

To separate ``a readout carries information'' from ``the classifier actively uses that information,'' we perform controlled readout interventions with both the trained front-end and classifier held fixed: for a chosen pair of adjacent bands, we preserve their pairwise mean and every remaining readout exactly while shrinking their difference $d$ halfway toward its training-set mean $\bar{d}_T$,
\begin{equation}
d' = \bar{d}_T + \tfrac{1}{2}\,(d - \bar{d}_T).
\end{equation}
We test two directional hypotheses (Table~\ref{tab:intervention}): (1)~shrinking the band 3--4 slope contrast to observe the rate at which 0.8\mm{} plates are misclassified as 1.0\mm{}; and (2)~jointly shrinking the band 2--3 slope and energy contrasts to observe changes in 1.0\mm{} recall.

\begin{table}[t]
\centering
\caption{\textbf{Steel-plate response to two contrast interventions.} Shifts are reported in percentage points with 95\% intervals across plate shapes. Rows 2 and 3 retain the trained front-end from Row 1 and train new classifiers from scratch.}
\label{tab:intervention}
\small
\begin{tabular}{lrr}
\toprule
  & Bands 3--4, slope contrast & Bands 2--3, slope \& energy\\
Front-end and classifier & 0.8\mm{} $\to$ 1.0\mm{} rate & 1.0\mm{} recall\\
\midrule
Selected structure, original MLP & $+14.12$ [6.64, 23.39] & $-14.93$ [$-22.51$, $-7.84$] \\
\quad Retrained MLP & $+15.11$ [7.09, 25.43] & $-15.58$ [$-25.18$, $-7.16$] \\
\quad Retrained linear classifier & $-0.50$ [$-20.88$, 14.89] & $-14.06$ [$-28.30$, $-3.49$] \\
\midrule
Raised-cosine bands, learned & $+7.44$ [3.23, 11.97] & $-15.61$ [$-25.69$, $-6.93$] \\
Rectangular bands, learned & $+6.90$ [2.87, 11.41] & $-15.88$ [$-28.30$, $-3.67$] \\
\midrule
Selected structure, frozen grid & $+5.80$ [0.12, 11.04] & $-29.42$ [$-44.36$, $-14.85$] \\
\bottomrule
\end{tabular}
\end{table}

Controlled interventions directly test whether the downstream MLP relies on adjacent-band contrasts (Table~\ref{tab:intervention}, Fig.~\ref{fig:intervention}a,b). On the selected structure with its original MLP, halving the band 3--4 slope contrast raises the 0.8\mm{}-to-1.0\mm{} misclassification rate by 14.12\pp{} (lowering 0.8\mm{} recall on 7 of 9 shapes, with added errors concentrated on the adjacent 1.0\mm{} class). Halving the band 2--3 slope and energy contrasts reduces 1.0\mm{} recall by 14.93\pp.

Fixing these two directional hypotheses in advance and re-testing them reproduces both signs on a freshly retrained MLP atop the fixed front-end ($+15.11\pp$ and $-15.58\pp$) as well as on learned raised-cosine ($+7.44\pp$ and $-15.61\pp$) and soft-edged rectangular ($+6.90\pp$ and $-15.88\pp$) bands.

Relative to the frozen geometric grid under the selected structure, learned bands yield a larger increase in the 0.8\mm{}-to-1.0\mm{} misclassification rate after the band 3--4 intervention ($+14.12$ vs.\ $+5.80\pp$) and a smaller drop in 1.0\mm{} recall after the band 2--3 intervention ($-14.93$ vs.\ $-29.42\pp$). The two alternative learned band shapes show band 3--4 shifts of roughly half the Gaussian magnitude ($+7.44\pp$ and $+6.90\pp$). Front-end learning thus shifts how the MLP balances the two contrasts rather than creating cross-band reliance from scratch.

Under a retrained linear classifier, the drop in 1.0\mm{} recall after the band 2--3 intervention persists ($-14.06\pp$), whereas the mean shift in the misclassification rate after the band 3--4 intervention is near zero ($-0.50\pp$). Strong sign reversals on two shapes offset positive shifts on the other seven (Table~\ref{tab:intervention}). This result indicates that consistent cross-shape reliance on the band 3--4 contrast depends on downstream classifier structure.

\subsubsection{Unified Measurement Interpretation of Band Centers and Cross-Band Contrast}
\label{sec:placement}

Compared against theoretical coincidence frequencies (8.43, 12.64, 15.80, and 25.28\kHz{} for 1.5, 1.0, 0.8, and 0.5\mm, with 0.5\mm{} above the 22.05\kHz{} Nyquist limit), the learned band layout presents an apparent paradox: in all 27 fits, band~2's center (median 8.195\kHz) falls within $\pm5\%$ of the 1.5\mm{} theoretical value (8.43\kHz), yet no band center lands within $\pm5\%$ of the 1.0\mm{} value (12.64\kHz). Instead, the crossover point of the normalized weights of bands 3 and 4 (medians 10.441 and 14.618\kHz; crossover median 12.384\kHz) falls within $\pm5\%$ of 12.64\kHz{} in 26 of 27 fits, where each band carries only 3.6\% and 5.6\% of its peak weight, so the front-end does not sample directly there.

To isolate how band geometry alone governs single-band sensitivity and cross-band contrast, we analyze an idealized frequency-transition model with a fixed transition shape and a variable transition frequency (Fig.~\ref{fig:intervention}c). Consider a step transition $S(f; f_c) = H(f - f_c)$ at frequency $f_c$ across the measurement domain $\mathcal{F}$. The in-band response under continuous normalized weights $w_k(f)$ is
\[
Q_k(f_c) = \int_{\mathcal{F}} w_k(f)\,S(f; f_c)\,\mathrm{d}f = \int_{f_c}^{f_{\max}} w_k(f)\,\mathrm{d}f.
\]
If the goal is maximum sensitivity to small shifts in transition frequency, then because
\[
\frac{\mathrm{d}Q_k}{\mathrm{d}f_c} = -w_k(f_c),
\]
local sensitivity peaks at the maximum of $w_k$, matching band~2's placement near the transition. If the goal is instead to robustly measure response contrast across opposite sides of the transition, the difference between bands 4 and 3 satisfies
\[
C(f_c) = Q_4(f_c) - Q_3(f_c), \qquad \frac{\mathrm{d}C}{\mathrm{d}f_c} = w_3(f_c) - w_4(f_c).
\]
At the interior crossover of the two bands, $w_3 - w_4$ changes sign from positive to negative; checking all stationary points and endpoints confirms that $C(f_c)$ attains its maximum there with zero first derivative, producing a broad flat-topped response around the transition (median $\ge 95\%$ plateau spanning 11.64--13.22\kHz). For smooth transitions, the corresponding extrema are governed by the peak of the response kernel $K_k = -\partial Q_k/\partial f_c$ and the sign-change locus of $K_3 - K_4$, reducing to the weight crossover in the step limit.

This geometric analysis aligns with the contrast interventions of Section~\ref{sec:intervention}: straddling the transition equips bands 3 and 4 to convert a local spectral change into a robust differential readout separating 0.8\mm{} from 1.0\mm{}. While the ideal contrast $C$ isolates this band-placement geometry and the empirical readout $D_4 - D_3$ additionally incorporates logarithmic compression and separate windowed slope fitting, both reflect the same underlying measurement principle.

\subsection{Cross-Classifier Parameter Reuse and Statistical Readout Substitution}
\label{sec:swap}

The preceding analyses focused on the original MLP trained jointly with the front-end. To assess whether learned front-end parameters transfer beyond their native classifier, and whether the advantage of explicit physical readouts over statistical summaries observed in Section~\ref{sec:substitution} depends on the classifier family, we freeze each readout family's own separately trained front-end in each fold and fit several classical classifiers with fixed hyperparameters to its unperturbed output readouts (Table~\ref{tab:swap}; preprocessing and classifier settings in Supplementary Table~S3).

\begin{table}[t]
\centering
\caption{\textbf{Transferring identical steel-plate readouts to alternative classifiers.} Reported are cell-balanced recall (\%) and, for learned slope and energy readouts, per-thickness recall.}
\label{tab:swap}
\small
\begin{tabular}{lrr}
\toprule
Front-end producing readouts & MLP & RBF-SVM\\
\midrule
Slope \& energy, frozen grid & 85.32 & 80.45 \\
Slope \& energy, frozen at theoretical $f_c$ & 85.14 & 83.89 \\
Slope \& energy, learned & 89.95 & 87.66 \\
Std \& mean, learned & 86.63 & 87.60 \\
\bottomrule
\end{tabular}

\vspace{0.6em}
\begin{tabular}{lrrrrr}
\toprule
Classifier using learned slope \& energy & Recall & 0.5\mm & 0.8\mm & 1.0\mm & 1.5\mm \\
\midrule
MLP (original) & 89.95 & 97.44 & 84.44 & 85.67 & 92.26 \\
RBF-SVM & 87.66 & 93.36 & 83.12 & 79.63 & 94.55 \\
Random forest & 79.39 & 96.70 & 84.75 & 42.79 & 93.32 \\
Gradient-boosted trees & 79.67 & 91.00 & 82.17 & 53.91 & 91.62 \\
\bottomrule
\end{tabular}
\end{table}

The learned physical layout transfers substantially beyond its native MLP, though performance varies markedly by classifier geometry. Paired with a radial-basis-function support vector machine (RBF-SVM), the frozen learned layout reaches 87.66\% recall---7.22\pp{} above the frozen geometric grid (80.45\%) and within 2.28\pp{} of the original MLP (from unrounded means)---showing that the adapted front-end retains much of its discriminative structure outside the original network. By contrast, axis-aligned tree ensembles---random forests (79.39\%) and gradient-boosted trees (79.67\%)---drop by roughly 10\pp, with errors concentrated on 1.0\mm{} plates (36.4\% and 26.7\% misclassified as 0.8\mm, respectively), consistent with the difficulty coordinate-aligned splits face in representing coupled cross-band combinations.

Statistical substitution reveals a further, unexpected convergence: whereas explicit slope and energy lead windowed standard deviation and mean by 3.32\pp{} under the MLP, switching to an RBF-SVM brings the two readout definitions into near-exact parity (87.66\% vs.\ 87.60\%, a difference of 0.07\pp; Fig.~\ref{fig:std}a). Paired segment-by-segment and seed-by-seed with equal weighting over all 36 cells and three seeds, the two RBF-SVMs agree on 92.8\% of predictions, with nearly identical exclusive-correct rates (3.2\% vs.\ 3.1\%) and only minor local confusion differences (1.0\mm{} misclassified as 0.8\mm{} at 4.5\% vs.\ 7.0\%). This close convergence suggests that windowed standard deviation, despite containing no explicit time derivative, implicitly encodes decay-rate information under the present signal regime.

\subsection{When Statistical Standard Deviation Preserves Physical Decay Rate}
\label{sec:std}

\begin{figure}[t]
\centering
\includegraphics[width=\linewidth]{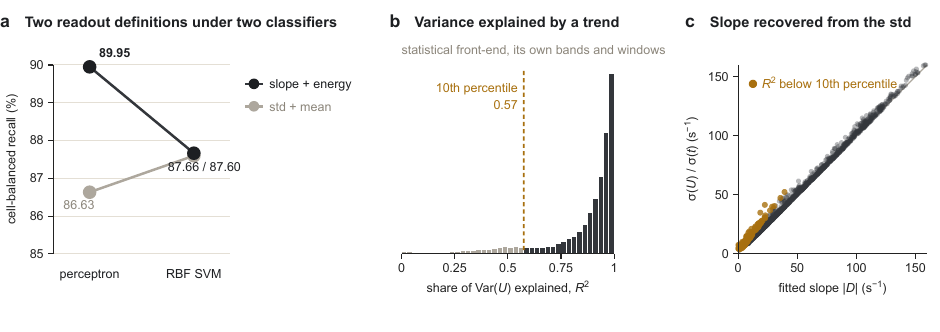}
\caption{\textbf{Why statistical readouts carry decay information. a}, Cell-balanced recall for both readout definitions under the MLP and RBF-SVM. \textbf{b}, Fraction of log-power variance explained by a linear trend across all 23,580 band curves evaluated within the statistical front-end's own bands and windows. \textbf{c}, Decay-slope magnitude reconstructed from standard deviation versus directly fitted slope magnitude; gold marks curves below the 10th percentile of explained variance. Summary means assign equal weight across bands within a segment, segments within a recording, recordings within each shape--thickness cell, seeds, and the 36 cells; the histogram and 10th percentile weight all 23,580 curves equally, and the scatter plot displays 1,800 curves sampled randomly from seed~42.}
\label{fig:std}
\end{figure}

This convergence follows directly from the exact variance decomposition of linear regression. Fixing a band and temporal weights $v$, regressing log-power $U$ on time $t$ with an intercept yields residuals $e$ orthogonal to $t$, so that
\begin{equation}
\Var_v(U) = D^2\,\Var_v(t) + \Var_v(e).
\label{eq:decomposition}
\end{equation}
Whenever the residual variance $\Var_v(e)$ is small relative to the trend variance, $\sigma_v(U)/\sigma_v(t) \approx \lvert D \rvert$: the weighted standard deviation of log-power divided by the window's effective timescale approximates the decay-slope magnitude. Furthermore, because the temporal weights $v_k(t)$ are shared across all recordings for a given band in a given trained front-end, $\sigma_{v_k}(t)$ is constant for that band within that front-end; $\sigma_v(U)$ is therefore directly proportional to $\lvert D \rvert$ up to residuals, allowing a downstream classifier to exploit decay magnitude without explicit division. In parallel, peak normalization during preprocessing already supplies a segment-level amplitude baseline, offering a plausible reason why omitting the explicit flash-frame reference $G(R)$ (Section~\ref{sec:substitution}) leaves RBF-SVM accuracy intact; isolating the residual contribution of $G(R)$ requires a dedicated control experiment.

Testing Eq.~\eqref{eq:decomposition} across all 23,580 measured curves within the statistical front-end's own learned bands and windows quantifies this link directly (Fig.~\ref{fig:std}b,c). A linear trend explains 85.8\% of log-power variance on average, and 99.45\% of curves exhibit negative slopes; against a mean slope magnitude of $43.7\,\mathrm{s}^{-1}$, the magnitude reconstructed from standard deviation deviates from the directly fitted slope by an average of just $2.0\,\mathrm{s}^{-1}$. Equation~\eqref{eq:decomposition} simultaneously delineates the validity boundaries of this approximation: first, because $D$ enters the variance decomposition only through $D^2$, standard deviation alone cannot recover its sign (benign here because free plate vibrations decay almost monotonically); second, non-negative residual variance systematically biases reconstructed magnitudes upward, as seen in the upward departure of curves below the 10th percentile of explained variance (0.57). Finally, Eq.~\eqref{eq:decomposition} characterizes an approximate, regime-dependent link in the information carried by the two representations---holding where decay is nearly linear and monotonic---rather than exact equivalence or proof that the SVM executes this inversion internally.

\subsection{Refining the Two Measurement Models from Learned Representations}
\label{sec:models}

\begin{figure}[t]
\centering
\includegraphics[width=\linewidth]{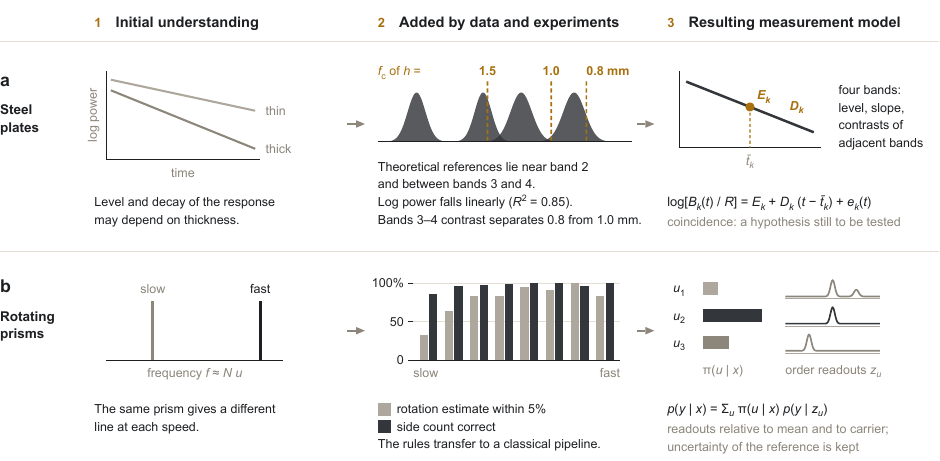}
\caption{\textbf{What the two experiments add to initial physical understanding.} For each system, panels progress left to right from initial physical intuition, to empirical findings contributed by data and intervention experiments, to the resulting refined measurement model.}
\label{fig:models}
\end{figure}

Synthesizing the verifications and analyses of Sections~\ref{sec:log}--\ref{sec:std}, we return to the initial physical concepts of Section~\ref{sec:systems} to state precisely what data-driven learning and follow-up experiments add to each acoustic measurement model (Fig.~\ref{fig:models}).

\subsubsection{Thickness-Dependent Band-Response Model for Steel Plates}

The linearization advantage of the logarithmic transform and its verification on real curves support modeling relative log-power within each learned band and effective time window as a linear decay plus residual:
\begin{equation}
\log\frac{B_k(t)}{R} = E_k + D_k\,(t - \bar{t}_k) + e_k(t),
\label{eq:steel-model}
\end{equation}
where $\bar{t}_k$ is the weighted mean time, $E_k$ and $D_k$ are the relative level and signed decay rate, and $e_k(t)$ is the residual in Eq.~\eqref{eq:decomposition}. Building on this form, single-group ablations (Section~\ref{sec:substitution}) establish the strong complementarity of level and slope, while contrast interventions (Section~\ref{sec:intervention}) identify the key role of adjacent-band decay contrast in separating neighboring thicknesses (halving the band 3--4 slope contrast raises 0.8\mm{}-to-1.0\mm{} misclassification by 14.12\pp; halving band 2--3 contrasts lowers 1.0\mm{} recall by 14.93\pp). Meanwhile, the theoretical coincidence-frequency scale $f_c(h) \approx 12.638\kHz \cdot (1\mm/h)$ provides a coherent physical reference scale for the learned layout: band~2 sits near the 1.5\mm{} scale to capture local shifts, whereas bands 3 and 4 straddle the 1.0\mm{} scale to maximize cross-band contrast. Together, these findings refine thickness identification into an acoustic measurement model grounded not in single-band absolute features, but in the four adaptive bands' relative log-energies $E_k$ and decay slopes $D_k$ of Eq.~\eqref{eq:steel-model}, leveraged through the adjacent-band contrasts amplified by this band placement.

\subsubsection{Order-Domain Measurement Model at Unknown Rotation Speeds}

In the rotating-prism system, our empirical findings synthesize into a tachometer-free order-domain measurement model that pairs gain-normalized envelope and sideband order spectra (Eq.~\eqref{eq:orders}) with probabilistic marginalization over harmonic-comb rotation-frequency candidates (Eqs.~\eqref{eq:comb} and~\eqref{eq:marginal}). Grounded in the scaling $f \approx Nu$, Eq.~\eqref{eq:orders} removes common recording gain across both amplitude-modulated envelope spectra and frequency-modulated carrier sidebands. Independent speed calibration (Table~\ref{tab:rotation}) shows that high side-count accuracy persists even where low-speed rotation-frequency point estimates lose lock, indicating that retaining the full candidate distribution and absorbing reference uncertainty via marginalization plays a central role in the model. Furthermore, transplanting the frozen harmonic-comb reference and carrier-sideband order features into a classical order-tracking pipeline achieves 96.87\% accuracy (Table~\ref{tab:prism}, Section~\ref{sec:systems-comparison}), matching the 120-epoch DPF (97.13\% learned, 97.04\% frozen). This ``cross-model reuse of measurement rules'' shows that the distilled tachometer-free measurement strategy is self-contained and portable across predictive paradigms, complementing the ``cross-classifier reuse of frozen learned parameters'' on steel plates (Section~\ref{sec:swap}).

\section{Discussion}
\label{sec:discussion}

\subsection{Division of Labor and Diagnostic Value of Differentiable Front-Ends}

Without requiring a complete analytical forward model or intermediate-quantity supervision, differentiable feature networks establish an actionable division of labor between physical priors and data-driven optimization: the researcher supplies the physical measurement description, parameter bounds or normalization rules, and a compact pool of candidate operators, while empirical extraction choices are resolved from target labels alone.

Across our two measurement systems, data feedback differs sharply across design choices. For discrete operator selection, nested cross-condition validation isolates the decisive operator---selecting logarithmic compression in 9/9 steel-plate folds and 7/8 prism folds---while showing limited sensitivity to secondary band-shape variants and consistently favoring a single modal structure across folds. For continuous parameters, the contrast between the two systems is physically revealing. On steel plates, physical theory bounds the spectral domain without specifying shared sampling coordinates, and full front-end adaptation lifts recall over both the frozen geometric grid ($+4.63\pp$) and bands fixed at theoretical coincidence frequencies ($+4.81\pp$), with band-center and bandwidth optimization accounting for most of the gain ($+3.67\pp$). On rotating prisms, per-recording dynamic reference estimation already reaches 97.04\% frozen at 120 epochs, and accuracy across five front-end learning rates remains closely clustered around the frozen baseline (96.69\%--97.30\%) without showing a consistent gain. Taken together, this contrast suggests that parameter learning is most useful when physical laws tell us what to measure but leave the concrete measurement location uncertain, whereas per-recording dynamic reference rules can already build much of the required invariance directly into the measurement procedure. Two experimental systems alone cannot establish a universal priority rule, because task difficulty, initialization quality, and performance ceilings also govern adaptation headroom---in particular, because the frozen prism baseline already sits near a high-accuracy ceiling, the present comparison cannot fully separate the effect of per-recording reference estimation from reduced headroom. Even within that boundary, comparing learned and frozen regimes under identical initializations provides a direct empirical check on where parameter adaptation contributes beyond fixed physical rules.

\subsection{Distinguishing Meaning, Reliance, and Physical Mechanism}

Compared with post-hoc black-box attribution, explicitly defined signed physical readouts turn a trained model into an active analytical instrument: they support controlled interventions that predict directional error shifts and serve as analytical benchmarks for interpreting alternative representations. Via the variance decomposition of Eq.~\eqref{eq:decomposition}, for instance, we quantitatively linked windowed standard deviation to decay slope under an RBF-SVM while delineating its loss of directional sign and upward bias under non-negligible residuals.

The three levels introduced in Section~\ref{sec:verification} remain distinct. Explicit operator construction and exact offline recomputation guarantee the \emph{physical definition} of each readout. Controlled intervention and classifier substitution probe \emph{model reliance}, which depends in part on downstream decision geometry. Predictive alignment alone does not establish the \emph{physical mechanism}.

For example, the retrained linear classifier yields a mean band 3--4 shift near zero because strong sign reversals on two shapes offset positive shifts on the other seven (Table~\ref{tab:intervention}). Both the original MLP and the retrained linear classifier nevertheless rely consistently on band 2--3 contrast.

Accurate side-count recognition frequently co-occurs with low-speed rotation-reference ambiguity. Likewise, alignment between learned steel-plate bands and theoretical coincidence frequencies serves as a quantitative hypothesis generator rather than standalone causal proof that coincidence radiation drives the observed acoustic decay, pointing directly to targeted physical measurements capable of testing the underlying mechanism.

\section{Conclusion}
\label{sec:conclusion}

This work addresses a core challenge in experimental measurement: when researchers can indicate the physical direction of informative signal properties yet cannot specify the exact extraction scheme a priori, can a model learn how to measure them while preserving physical interpretability, thereby combining the predictive strength of end-to-end optimization with the transparency of handcrafted features? Differentiable feature networks answer this question by delegating empirical extraction decisions back to data: discrete structures are chosen through cross-condition validation, continuous parameters are jointly optimized with a low-capacity classifier under physical bounds using only the predictive loss, and intermediate readouts strictly retain fixed physical definitions and units.

Two acoustic systems governed by coupled physical factors not only validate strong generalization across unseen experimental conditions, but also demonstrate how interpretable readouts feed back to deepen measurement understanding. In steel-plate thickness identification, controlled interventions and band-layout analysis uncover the key role of cross-band decay contrast in distinguishing adjacent thicknesses, refining an initial intuition that decay varies with thickness into a quantitative measurement model integrating band levels, decay slopes, and cross-band contrasts, while clarifying the mathematical relationship between statistical summaries and physical decay rates. In rotating-prism side-count identification, independent calibration exposes the dissociation between low-speed rotation-reference ambiguity and accurate side-count recognition, highlighting the value of retaining multi-candidate references with probabilistic weights and yielding order-domain rules directly transferable to classical signal-processing pipelines. In both systems, the researcher does more than optimize a predictor: using the very same physically defined, independently recomputable, and intervenable intermediate quantities, they test and refine the physical measurement strategy itself, learning to measure through prediction.

\section*{Acknowledgements}
This work was supported by the Xiyuan Program of Fudan University's Undergraduate Research Opportunities Program (FDUROP).

\smallskip\noindent\textbf{Declaration of generative AI use.} During the preparation of this manuscript, the authors used Claude (Anthropic) to assist with coding and refactoring analysis scripts, checking formatting and statistical consistency, and refining the clarity and phrasing of the English text. All experimental measurements, physical modeling, data verification, and scientific conclusions were independently reviewed and validated by the authors, who take full responsibility for the accuracy, interpretation, and integrity of the published work.

\section*{Author contributions}
\textbf{Beining Pan}: Methodology, Software, Investigation (lead), Formal analysis, Validation, Visualization, Writing -- original draft, Writing -- review \& editing. \textbf{Chongwen Sun}: Conceptualization (lead), Methodology, Software, Investigation (supporting), Formal analysis, Writing -- original draft, Writing -- review \& editing. \textbf{Yixiao Chen}: Investigation (supporting). \textbf{Guanqi Chen}: Conceptualization (supporting). \textbf{Xinyuan Wei}: Supervision, Project administration, Writing -- review \& editing.

\section*{Conflict of interest}
The authors declare that they have no competing interests.

\bibliographystyle{unsrtnat}
\bibliography{references}

\clearpage


\section*{Supplementary material}

Supplementary Information

# Learning to Measure: Differentiable Feature Networks for Physical Signals


Beining Pan[*] Chongwen Sun[*] Yixiao Chen Guanqi Chen Xinyuan Wei[†]

*Department of Physics, Fudan University, 220 Handan Road, Shanghai 200433, China*

[*]These authors contributed equally. [†]Corresponding author: xinyuanwei@fudan.edu.cn
Beining Pan: 24300190002@m.fudan.edu.cn, ORCID 0009-0006-6919-9822
Chongwen Sun: ORCID 0009-0001-0979-1959



*Description:* Rotating-prism learning-rate sensitivity results (Table S1), continuous front-end parameter bounds and initializations (Table S2), classifier-substitution settings on steel plates (Table S3), and methodological details covering statistical testing (Note 1), steel-plate coincidence frequencies (Note 2), rotating-prism front-end implementation (Note 3), and rotating-prism CNN and classical order-tracking baselines (Note 4).


## Supplementary Table S1: Front-End Learning-Rate Sweep on Rotating Prisms

To verify whether the lack of measurable gain from unfreezing shared front-end parameters on the rotating-prism task depends on the training budget or front-end step size, we extend the selected structure (Gaussian carrier band with logarithmic spectral transform) to 120 epochs—matching the training budget of the 120-epoch physical-spectrum CNN in the main text—and sweep five front-end peak learning rates spanning $1 \times 10^{-4}$ to $1 \times 10^{-2}$ (Table S1). Across all learned settings, final training loss decreases relative to the frozen baseline (from 0.275 down to 0.144–0.257), yet held-out accuracy across unseen rotation speeds remains tightly clustered around the frozen front-end (96.69%–97.30% vs. 97.04%). All five speed-paired 95% intervals span zero, and all Holm-corrected $p$-values equal 1.000. At the two highest learning rates ($3 \times 10^{-3}$ and $1 \times 10^{-2}$), the carrier-band center reaches its search boundary in all 24 fold–seed runs (8 speeds × 3 seeds).

**Table S1. Front-end peak learning-rate ablation on rotating prisms at 120 epochs.** All runs use the selected structure, reporting three-seed mean accuracy (%) and speed-paired differences relative to the frozen regime (percentage points, pp) with 95% intervals, along with win/tie/loss counts across the eight held-out speed settings. Holm-corrected $p$-values versus frozen equal 1.000 across all five learning rates.

| Front-end peak LR | Accuracy (%) | vs. frozen (pp) | W/T/L (speeds) |
|---|---:|---:|---:|
| Frozen (0) | 97.04 [94.69, 99.04] | – | – |
| $1 \times 10^{-4}$ | 96.69 [93.75, 98.87] | −0.35 [−1.30, +0.52] | 2/4/2 |
| $3 \times 10^{-4}$ | 97.21 [94.17, 99.22] | +0.17 [−1.04, +1.31] | 4/2/2 |
| $1 \times 10^{-3}$ (default) | 97.13 [93.73, 99.39] | +0.09 [−1.65, +1.67] | 4/1/3 |
| $3 \times 10^{-3}$ | 96.95 [94.10, 99.04] | −0.09 [−1.39, +1.31] | 2/2/4 |
| $1 \times 10^{-2}$ | 97.30 [94.78, 99.30] | +0.26 [−0.78, +1.40] | 3/2/3 |

## Supplementary Note 1: Paired Confidence Intervals and Multiple-Comparison Procedures

All uncertainty intervals and hypothesis tests reported in the main tables and Table S1 are computed at the level of held-out experimental conditions rather than individual segments, so that recordings sharing a held-out plate shape or rotation speed are never treated as independent replicates:

- **Pairing units and condition weights.** Steel-plate comparisons pair models across the 9 held-out planar shapes, and rotating-prism comparisons pair models across the 8 held-out rotation-speed settings. For multi-seed models, per-condition metrics (cell-balanced recall within each held-out shape; accuracy within each held-out speed setting) are averaged over the three random seeds prior to pairing or resampling, whereas deterministic classical order-tracking pipelines in Main Text Table 3 produce a single set of predictions and are evaluated directly without seed averaging. Steel-plate shapes receive equal weights, whereas rotation-speed settings are weighted by their recording counts (seven settings with 48 recordings and one with 47, totaling 383 recordings) to preserve the pooled accuracy metric.
- **Multiple-comparison families.** In the steel-plate parameter ablation (Main Text Table 5), Holm step-down correction (S. Holm, *Scand. J. Stat.* **6**, 65–70, 1979) is applied across the seven-comparison family comprising the four front-end ablations versus full learning, full learning versus each single-readout group (slope-only and energy-only), and band-only learning versus the frozen geometric grid. In the rotating-prism learning-rate sweep (Table S1), Holm correction is applied across the five front-end learning rates compared against the frozen baseline.
- **Resampling and sign-flip test implementation.** Condition-level 95% confidence intervals (including the steel-plate contrast interventions in Main Text Table 7) are computed by nonparametric bootstrap resampling across held-out experimental conditions with replacement using 20,000 replicates (`numpy.random.default_rng(42)`), taking the 2.5th and 97.5th percentiles of the resampled weighted mean distribution rather than treating individual segments or seeds as independent units. For each paired comparison, we enumerated all possible sign assignments to the condition-level differences ($2^9 = 512$ on steel plates; $2^8 = 256$ on rotating prisms) and calculated the two-sided $p$-value as the proportion of assignments whose absolute weighted mean difference was at least as large as the observed one. The bootstrap intervals are unadjusted, whereas the reported $p$-values are Holm-corrected within each comparison family. Consequently, a 95% bootstrap interval may exclude zero even when the adjusted $p$-value exceeds 0.05.

## Supplementary Note 2: Steel-Plate Coincidence Frequency and Search-Range Calculation

In Main Text Section 4.1, the thin-plate coincidence frequency—at which the flexural-wave phase speed matches the speed of sound in air—is evaluated from

$$f_c(h) = \frac{c_0^2}{2\pi h} \sqrt{\frac{12\rho\,(1-\nu^2)}{E}},$$

using standard constants for air and grade 304 stainless steel: speed of sound $c_0 = 343\,\mathrm{m\,s^{-1}}$, plate density $\rho = 8000\,\mathrm{kg\,m^{-3}}$, Young's modulus $E = 193\,\mathrm{GPa}$, and Poisson's ratio $\nu = 0.29$. Substituting these constants gives the scaling $f_c(h) \approx 12.638\,\mathrm{kHz} \cdot (1\,\mathrm{mm}/h)$. Evaluating this expression at the four target thicknesses yields:

- **Target plate classes:** $h = 0.5\,\mathrm{mm} \Rightarrow 25.28\,\mathrm{kHz}$ (above the 22.05 kHz Nyquist frequency at 44.1 kHz sampling); $h = 0.8\,\mathrm{mm} \Rightarrow 15.80\,\mathrm{kHz}$; $h = 1.0\,\mathrm{mm} \Rightarrow 12.64\,\mathrm{kHz}$; and $h = 1.5\,\mathrm{mm} \Rightarrow 8.43\,\mathrm{kHz}$ (rounded to 25.3, 15.8, 12.6, and 8.4 kHz in Section 4.1).
- **Search-range endpoints:** Evaluating the same expression at thickness bounds $h = 3.0\,\mathrm{mm}$ and $h = 0.6\,\mathrm{mm}$ yields 4.21 kHz and 21.06 kHz, establishing the 4.2–21.1 kHz frequency search range for band centers. These two endpoint thicknesses serve strictly to delimit the search domain and are not experimental target classes.

## Supplementary Note 3: Rotating-Prism Envelope Branch, Spectral Whitening, and Harmonic-Comb Implementation

Each rotating-prism recording is demodulated at 3 kHz, low-pass filtered at 180 Hz, resampled to 441 Hz, and segmented into a 14 s complex baseband waveform. The three spectral branches, partial whitening stage, and harmonic-comb candidate scorer are implemented as follows:

- **Envelope branch versus carrier sidebands.** On the envelope branch, the complex baseband FFT frequency offset $\Delta f$ is mapped back to carrier frequency coordinates $3000\,\mathrm{Hz} + \Delta f$. The learnable carrier-centered band response (Gaussian, raised-cosine, or soft-edged rectangular) is applied exclusively on this branch, followed by an inverse FFT and squared-magnitude power calculation. For the logarithmic, square-root, and learnable-power routes, the time-domain power envelope undergoes logarithmic compression (with a numerical stability floor) prior to mean removal and Hann windowing; the identity control omits this envelope compression and uses raw power. Computing the FFT magnitude yields the envelope amplitude spectrum $A_{\mathrm{e}}(f)$. By contrast, the upper and lower sideband amplitude spectra $A_+(f)$ and $A_-(f)$ are taken directly from the two-sided FFT of the Hann-windowed complex baseband without passing through the learnable carrier band. The selected spectral-amplitude transform $G$ is then applied uniformly to all three amplitude spectra to obtain $L_s(f) = G(A_s(f))$ for $s \in \{\mathrm{e}, +, -\}$.
- **Log-frequency grid and partial whitening.** To score candidate rotation frequencies, each transformed spectrum $L_s(f)$ is first linearly interpolated from the uniform FFT frequency axis onto a shared 1,200-point log-spaced frequency grid spanning 0.2–100 Hz, yielding gridded spectra $X_s$. Partial whitening subtracts a smoothed spectral background:

  $$\tilde{X}_s = X_s - \gamma\,\mathrm{MA}(X_s),$$

  where $\mathrm{MA}(\cdot)$ is a moving average over a 0.9-octave span converted to an odd window length in log-grid bins using edge-value replication at the grid boundaries.
- **Harmonic-comb scoring and unwhitened order readouts.** A set of 400 log-spaced candidate rotation frequencies $u$ covering 0.3–3 Hz is evaluated by sampling each whitened gridded spectrum $\tilde{X}_s$ at 12 integer harmonics $ku$ ($k = 1, \ldots, 12$), forming the normalized weighted sum $\sum_{k=1}^{12} a_k \tilde{X}_s(ku) / \sum_{k=1}^{12} a_k$ across the three branches (distinct from the initial

uniform-FFT-to-grid interpolation step) and converting the resulting scores $H(u)$ into softmax weights $\pi_\theta(u \mid x)$ with temperature $\tau$. Order-domain readouts $z_u^{\mathrm{e}}(r)$ and $z_u^{\pm}(r)$ for $r \in \{0.5, 1, \ldots, 24\}$ return to the unwhitened transformed spectra $L_s$ (retaining $G$). Classification marginalizes $p_\phi(y \mid z_u)$ across all 400 candidates, whereas post-hoc speed calibration independently computes the local weighted geometric mean $\hat{u}$ over the $\pm 6$ grid offsets around the maximum-scoring candidate.

## Supplementary Table S2: Continuous Front-End Parameters, Physical Bounds, and Initializations

Table S2 summarizes all 16 trainable continuous parameters of the selected structure (Gaussian band with logarithmic transform) in each acoustic system, together with their physical units, bounded optimization intervals, and initializations (which also define the frozen baselines). Freezing shared parameters in the rotating-prism system holds these 16 parameters fixed while per-recording candidate weights $\pi_\theta(u \mid x)$ still adapt dynamically to each recording. In the learnable-power candidate structures (Main Text Table 4), one additional shared exponent $\alpha \in [0.1, 1]$ (initialized at 0.5) is optimized and is not counted among the 16 parameters of the selected structure.

**Table S2. Continuous front-end parameters for the selected structure (Gaussian band with logarithmic transform) in both measurement systems.** Parameter counts total 16 per system.

| Parameter and role | Count | Unit | Bounds | Initialization |
| --- | ---: | --- | --- | --- |
| *Rotating-prism front-end (16 shared parameters)* | | | | |
| Carrier-band center (envelope) | 1 | Hz | 2950–3050 | 3000 |
| Gaussian bandwidth ($\log_2$ FWHM) | 1 | octave | 0.03–0.12 | 0.06 |
| Harmonic-comb tooth weights $a_k$ | 12 | dimensionless | $10^{-3}$–$10^{3}$ each | 1 each |
| Candidate softmax temperature $\tau$ | 1 | score scale | 0.01–1 | 0.1 |
| Background-subtraction strength $\gamma$ | 1 | dimensionless | 0.25–1 | 0.5 |
| *Steel-plate front-end (16 shared parameters)* | | | | |
| Band centers $c_k$ | 4 | kHz | 4.2–21.1 | 5.15, 7.70, 11.52, 17.23 |
| Bandwidths $b_k$ ($\log_2$ FWHM) | 4 | octave | 1/6–1/3 | 1/4 each |
| Temporal window starts $t_{0,k}$ | 4 | ms | 1–300 | 10 each |
| Temporal window durations $T_k$ | 4 | ms | 10–1000 | 200 each |

## Supplementary Note 4: Rotating-Prism Physical-Spectrum CNN and Classical Order-Tracking Pipelines

To clarify the physical priors and feature rules compared in Main Text Table 3, we document the matched-budget physical-spectrum CNN and the three progressive classical order-tracking controls:

- **Matched-budget physical-spectrum CNN (120 epochs).** The CNN takes as input the three-channel stacked gridded physical spectra (envelope, upper sideband, and lower sideband) produced by the frozen rotating-prism front-end's spectral grid stage (distinct from the unwhitened candidate order readouts in Note 3). It is trained for 120 epochs with the same

training-time stretching augmentation as 120-epoch DPF, without receiving an explicit rotation-frequency reference or performing candidate-based order alignment.

- **Tachometer-free order tracking (88.51%).** For each recording segment, a single rotation frequency is estimated from the envelope spectrum via a five-harmonic product spectrum (HPS). The signal is then resampled by equal-angle interpolation to obtain an envelope order spectrum, paired with a classical classifier whose choice and hyperparameters are selected strictly via inner cross-validation across the training rotation speeds.
- **+ time-stretching augmentation (92.43%).** Retains the exact HPS order-tracking pipeline while adding four time-stretched copies per training recording during training; held-out test recordings remain unperturbed.
- **+ DPF harmonic comb & sidebands (96.87%).** Retains the training-time stretching augmentation and inner-fold classical classifier selection, replaces the five-harmonic HPS single-speed estimator with the frozen DPF harmonic-comb point reference, and concatenates carrier upper- and lower-sideband order features with the envelope order spectrum. This control transplants the frozen point-reference rule and sideband order features without adopting DPF's full 400-candidate probabilistic marginalization classifier; because both additions are introduced together, the gain reflects their combined portability rather than a separate attribution to either rule alone.

## Supplementary Table S3: Classifier-Substitution Settings on Steel Plates

In Main Text Section 6.4 (Table 8), alternative classifiers are trained on unperturbed 8-dimensional readouts extracted from frozen front-ends in each outer fold. Crucially, the physical readout family (decay slopes and relative energies) and the statistical readout family (windowed standard deviations and means) each use their own separately trained and frozen front-end rather than sharing a single set of bands and windows. For every fold and each of the three front-end random seeds (42, 7, and 123), the downstream classifier is fit solely on the eight training shapes and evaluated once on the held-out ninth shape; cell-balanced recall is then averaged over the three front-end seeds. Table S3 lists the standardization protocol, fixed hyperparameters, and classifier random states.

**Table S3. Preprocessing and fixed hyperparameters for steel-plate classifier substitution (Main Text Table 8).** Classifier `random_state` applies to stochastic tree learners and is distinct from the three front-end training seeds (42, 7, and 123).

| Classifier | Input scaling | Fixed hyperparameters | Random state |
| --- | --- | --- | --- |
| MLP (original) | Built-in BatchNorm | 2 hidden layers, 64 units each<br>(jointly trained with front-end) | Front-end seed<br>(42, 7, 123) |
| RBF-SVM | `StandardScaler`<br>(fit on train fold only) | $C = 10$, $\gamma = 0.125$<br>(fixed; no per-fold grid search) | Deterministic |
| Random forest | None (raw readouts) | 300 trees, `min_samples_leaf` = 2 | 42 |
| Histogram GBDT | None (raw readouts) | `log_loss`, lr = 0.05, 150 iterations,<br>$\leq 15$ leaves, `min_samples_leaf` = 20,<br>$L_2 = 1$, early stopping disabled | 42 |


\end{document}